\documentclass[11pt]{article}

\RequirePackage{amsthm,amsmath,amsfonts,amssymb}
\usepackage{color}
\usepackage{booktabs}
\usepackage{multirow}
\usepackage{ifthen}
\usepackage{url}
\usepackage{subcaption}
\usepackage{enumitem}
\usepackage{natbib}
\usepackage{placeins}

\usepackage{tikz}
\usetikzlibrary{positioning,arrows.meta,shapes.geometric,shapes.misc,fit}
\tikzset{
  semithick,
  >={Stealth[width=1.5mm,length=2mm]},
  obs1/.style={name=#1,circle,inner sep=8pt,label=center:$#1$},
  obs/.style 2 args={name=#1,circle,inner sep=8pt,label=center:$#2$},
   variable/.style={circle,draw,minimum size=7mm,inner sep=1pt},
  response/.style={rectangle,draw,minimum size=7mm,inner sep=2pt}
}

\usepackage[bibliography=common,appendix=append]{apxproof} 

\usepackage{caption}
\usepackage[aboveskip=-1pt,belowskip=-1pt]{subcaption}

\theoremstyle{plain}
\newtheorem{theorem}{Theorem}
\newtheorem{lemma}[theorem]{Lemma}
\newtheorem{corollary}[theorem]{Corollary}

\theoremstyle{definition}
\newtheorem{definition}[theorem]{Definition}

\newtheorem{remark}[theorem]{Remark}

\newcommand{\restatedname}{}
\theoremstyle{plain}
\newtheorem*{restatedresult}{\restatedname}
\newcommand{\restateresult}[3]{\renewcommand{\restatedname}{#1~\ref{#2}}\begin{restatedresult}#3\end{restatedresult}}

\newcommand{\cond}{\,\vert\,}
\newcommand{\doo}{\textrm{do}}

\newcommand{\NA}{\textrm{NA}}

\newcommand\indep{\protect\mathpalette{\protect\independenT}{\perp}}
\def\independenT#1#2{
  \mathrel{\rlap{$#1#2$}\mkern2mu{#1#2}}
}

\DeclareMathOperator{\val}{val}

\DeclareMathOperator{\paOP}{pa}
\newcommand{\pa}[1][]{
  \ifthenelse{\equal{#1}{}}
  {\paOP}
  {\paOP_{#1}}
}

\DeclareMathOperator{\chOP}{ch}
\newcommand{\ch}[1][]{
  \ifthenelse{\equal{#1}{}}
  {\chOP}
  {\chOP_{#1}}
}

\DeclareMathOperator{\deOP}{de}
\newcommand{\de}[1][]{
  \ifthenelse{\equal{#1}{}}
  {\deOP}
  {\deOP_{#1}}
}

\DeclareMathOperator{\anOP}{an}
\newcommand{\an}[1][]{
  \ifthenelse{\equal{#1}{}}
  {\anOP}
  {\anOP_{#1}}
}

\newcommand{\+}[1]{\ensuremath{\mathbf{#1}}}
\newcommand{\sG}{\mathcal{G}}
\newcommand{\sH}{\mathcal{H}}
\newcommand{\sM}{\mathcal{M}}
\newcommand{\sI}{\mathcal{I}}

\newcommand{\ra}{\rightarrow}

\newcommand{\da}{\leftrightarrow}

\title{Proving Nonidentifiability in Causal Inference and Missing Data Problems by Extending Elementary Constructions}

\author{Juha Karvanen\\
Department of Mathematics and Statistics\\
University of Jyväskylä, Finland\\
juha.t.karvanen@jyu.fi 
}

\begin{document}

\maketitle

\begin{abstract}
Identifiability is a key concept in causal inference and missing data problems. Proving the nonidentifiability of a causal or statistical quantity in a nonparametric setting can be a demanding task because, in the general case, the proof requires constructing two models that agree on everything observable but disagree on the quantity of interest. The constructions may also need to satisfy faithfulness and positivity requirements.
We present tools for creating extended nonidentifiability constructions from existing ones both with and without the faithfulness requirement.
We also show that requiring faithfulness for all variables other than the response indicators and proxy variables never makes a nonidentifiable quantity identifiable.
To illustrate the proposed tools, we prove nonidentifiability in some data fusion problems and derive new sufficient graphical criteria for the nonidentifiability of the target law in missing data problems.\\
~\\
Keywords: causality, identification, faithfulness, data fusion, missing data
\end{abstract}
\section{Introduction} \label{sec:intro}

In causal inference and missing data problems, a quantity of interest is identifiable if the assumed causal graph and the distributions of the available data determine it uniquely.
If the quantity of interest is not identifiable, it cannot be estimated from the available data without further assumptions. Settings where necessary and sufficient conditions for nonparametric identifiability are known include identification of a causal effect from a single observational data source \citep{HUANGVALTORTA,Shpitser2006ID} and identification of the full law, i.e., the joint distribution of data variables and response indicators, from missing data \citep{pmlr-v119-nabi20a}. Settings where a complete characterization of nonparametric identifiability has not yet been  established include identification of the target law, i.e., the joint distribution of data variables, from missing data \citep{Mohan2013missingdata,pmlr-v115-bhattacharya20b}, and causal data fusion \citep{Bareinboim2016datafusion} with arbitrary data sources \citep{dosearch} for which do-calculus \citep{pearl_1995} has recently been shown to be incomplete \citep{kivva2026incompleteness}.

The foundational way to prove nonidentifiability is to create a construction of two models that agree on all available information but disagree on the quantity of interest. The constructions presented in the literature typically involve only a few binary variables. Examples include a construction demonstrating nonidentifiability of a causal effect under confounding \citep{greenland1986identifiability,pearl_1995}, a construction demonstrating nonidentifiability of the target law in the ``criss-cross'' structure \citep{nabi2023testability}, and constructions demonstrating nonidentifiability in data fusion problems \citep{karvanen2021dosearch}. Finding a construction is a nontrivial task, although large language models can assist in the process.

In this paper, we present tools that allow us to derive new nonidentifiability constructions from  existing ones. We extend a graphical model by adding vertices and edges or by replacing existing vertices and edges with more complicated structures. We give sufficient conditions under which nonidentifiability in the original graph implies nonidentifiability in the extended graph. Sequential application of these operations allows us to extend the constructions for elementary structures to general structures. The complementary problem of finding graphical operations that make a nonidentifiable causal effect identifiable was considered by \citet{vaananen2026what} in the case of a single observational data source.

We consider the general causal effect identification problem with missing data \citep{dosearch}. There are several data sources that may be observational or experimental. Some variables may have missing values in some data sources, in which case the model also includes response indicators and observed proxy variables. The input distributions that describe the available information are restricted only by the role of the proxy variables. 

The models in a construction may also need to satisfy the faithfulness and positivity requirements. Faithfulness means that the distribution represented by a model and the corresponding graph imply exactly the same conditional independence relations. Faithfulness makes constructions harder to find because the dependencies it requires must not allow proximal-inference \citep{Kuroki_2014,Wang2018proxy,Ghassami2025proximalmediators} or shadow-variable methods \citep{miao2024identification} to identify the query from the given inputs.
The positivity condition for discrete variables requires that all combinations of value assignments on the full Cartesian product of the variable state spaces have positive probability. Violations of this condition may enable or disable identification, depending on the situation \citep{tikka2024monotone}. 

The proposed tools are applied to problems for which a complete characterization of nonparametric identifiability is not yet available. We extend nonidentifiability constructions for causal data fusion \citep{karvanen2021dosearch}, derive new sufficient graphical criteria for the nonidentifiability of the target law by extending the self-censoring and criss-cross structures, and consider a data fusion problem where the nonidentifiability is caused by missing data. We also show that requiring faithfulness with respect to the data variables does not make any nonidentifiable query identifiable.

Section~\ref{sec:preliminaries} introduces the notation and the identification problem. Section~\ref{sec:extending} presents the extension operations without faithfulness, with faithfulness for the data variables and with faithfulness for all variables. Section~\ref{sec:applications} applies the results. Appendix~\ref{app:constructions} gives the nonidentifiability constructions used as starting points in the missing data examples, and Appendix~\ref{app:proofs} contains the proofs and additional remarks.

\section{Preliminaries} \label{sec:preliminaries}
The reader is expected to have an understanding of the basics of causal inference and graph theory. We use uppercase letters to denote random variables and lowercase letters to denote their values. The presentation assumes discrete variables, except that latent variables may be continuous. The set of possible values of variable $X$ is finite and denoted by $\val(X)$. The shortcut notation $p(x)$ is used for the probability $P(X=x)$. Sets of variables and their value assignments are written in bold. For singleton sets, we omit braces and write $X$ instead of $\{X\}$.  We use the same symbols to refer to both random variables and vertices. For a graph $\sG$, the sets of parents and children of a vertex set $\+A$ are denoted by $\pa(\+A)$ and $\ch(\+A)$, respectively.

Following \citet{pearl_2009}, we define structural causal models as follows:
\begin{definition}[Structural causal model] \label{def:scm}
A \emph{structural causal model} (SCM) $\sM$ is a tuple $(\+V, \+U, \+F, p)$, where
\begin{enumerate}
  \item $\+V$ and $\+U$ are disjoint sets of random variables.
    \item $\+F$ is a set of functions such that each $f_i \in \+ F$ maps values of $\pa(V_i)$ to a value of $V_i$, where $\pa(V_i) \subset (\+V \cup \+U) \setminus V_i$.  In other words, each $V_i$ is defined by the structural equation $V_i=f_i(\pa(V_i))$.
  \item Variables $\+U$ are mutually independent and $p$ is their joint probability distribution.
\end{enumerate}
\end{definition}
We consider recursive SCMs where each $V_i \in \+V$ can be uniquely expressed as a function of $\+U$ by recursive substitution of parents $\pa(V_i)$.
The directed acyclic graph (DAG) $\sG(\+ V \cup \+ U,\+E)$ induced by an SCM $\sM$ has a vertex for each member of $\+V \cup \+ U$, and a directed edge from each member of $\pa(V_i)$  
to $V_i$ for all $V_i \in \+V$.
An SCM also induces an \emph{acyclic directed mixed graph} (ADMG) \citep{richardson2003markov,richardson2023nested} $\sG=(\+V,\+E_{\ra},\+E_{\da})$ by the latent projection \citep{verma1990} of the induced DAG. 
A distribution $p(\+V)$ is Markov relative to an ADMG if any \emph{m-separation} relation of the graph implies the corresponding conditional independence in $p(\+V)$ \citep{pearl_1995,richardson2003markov}. For a set of vertices $\+W$, we denote by $\sG[\+W]$ the subgraph of $\sG$ induced by $\+W$, i.e., the ADMG whose vertices are $\+W$ and whose edges are the edges of $\sG$ between members of $\+W$.

An interventional distribution $p(\+A=\+a \cond \doo(\+B=\+b))$ describes the causal effect of $\+B$ on $\+A$ and is defined as the marginal distribution of $\+A$ in the submodel $\sM_{\+b}$  defined as follows \citep{pearl_2009}.
\begin{definition}[Submodel] \label{def:submodel}
A \emph{submodel} $\sM_{\+b}$ of an SCM $\sM$ obtained from an intervention $\doo(\+b)$ is an SCM $(\+ V, \+ U, \+ F', p)$ where $\+ F'$ is obtained from $\+ F$ by replacing, for each $B \in \+B$, the structural function associated with $B$ by a constant function that outputs the corresponding value in $\+b$.
\end{definition}

A missing data model is conceptually an extension of a causal model but can be defined as a special case of SCMs.
\begin{definition}[Missing data model] \label{def:missingdatamodel}
An SCM $\sM=(\+V, \+U, \+F, p)$ is a \emph{missing data model} if $\+V = \+O \cup \+X \cup \+R \cup \+X^*$, where the sets $\+O,\+X,\+R,\+X^*$ are pairwise disjoint, $\+O \cup \+X$ are called data variables, $\ch(\+R) \cap (\+X \cup \+O) = \emptyset$, $\ch(\+X^*)=\emptyset$, $|\+X|=|\+X^*|$, $\val(R)=\{0,1\}$ for all $R \in \+R$, and for each $X \in \+X$, there is exactly one response indicator $R_X \in \+R$ and
exactly one observed proxy $X^* \in \+X^*$ defined deterministically by
\[
 X^* = \begin{cases} X, & R_X=1,\\ \NA, & R_X=0, \end{cases}
\]
and $R_X \neq R_Y$ for distinct $X,Y \in \+X$.
\end{definition}
Edges $X \ra Y$ or $X \da Y$, where  $X,Y \in \+R$ or  $X \in \+O \cup \+X$ and $Y \in \+O \cup \+X \cup \+R$, are called permissible. Definition~\ref{def:missingdatamodel}  deliberately allows members of $\+R$ that are not response indicators for any member of $\+X$ and are not parents of any proxies. In other words, Definition~\ref{def:missingdatamodel} also covers models without missing data where some variables are known to be binary. Unless otherwise stated, we present all results for missing data models with the understanding that either $\+O$ or  $\+X \cup \+R \cup \+X^*$ may be empty. We apply the convention $\+X^* = \emptyset$ if the model does not include missing data. In the missing data context, the distributions $p(\+O,\+X,\+R)$, $p(\+O,\+X)$ and $p(\+O,\+X^*,\+R)$ are called the \emph{full law}, the \emph{target law} and the \emph{observed data law}, respectively.

We require all models to fulfill the positivity condition defined as follows. 
\begin{definition}[Positivity] \label{def:positivity}
 An SCM  $(\+V, \+U, \+F, p)$ fulfills the \emph{positivity condition} if, for $\+W=\+V \setminus \+X^*$,
\[
p(\+W=\+w)>0 \quad \textrm{ for all } \+w \in \prod_{W_i \in \+W} \val(W_i),
\]
where the product refers to the Cartesian product of sets.
\end{definition}
Definition~\ref{def:positivity} allows the proxies to be deterministic functions of other variables but forbids deterministic relations among the variables in $\+V \setminus \+X^*$.
Some results also require the faithfulness assumption that may concern all variables or a subset. 
\begin{definition}[Faithfulness] \label{def:faithfulness}
An SCM $(\+V, \+U, \+F, p)$ is \emph{faithful} to the induced ADMG $\sG$ \emph{with respect to} $\+W \subseteq \+V \setminus \+X^*$ if, for disjoint sets $\+A,\+B,\+C \subseteq \+W$,
\[
\+A \indep \+B \cond \+C \textrm{ in } p(\+V) \textrm{ if and only if } \+A \textrm{ and } \+B \textrm{ are m-separated by } \+C \textrm{ in } \sG.
\]
An SCM is \emph{faithful} to $\sG$ if it is faithful to $\sG$ with respect to $\+V \setminus \+X^*$.
\end{definition}

In the general causal effect identification problem, several data sources are available, and we examine the identifiability of a query $p(\+A_Q \cond \doo(\+B_Q), \+C_Q)$, where $\+B_Q$ and $\+C_Q$ but not $\+A_Q$ may be empty. The available information consists of ADMG $\sG(\+V)$ and a finite collection of $m$ \emph{input distributions} $\sI = \{p(\+A_i \cond \doo(\+B_i),\+C_i)\}_{i = 1}^m$,  where the sets $\+ A_i, \+ B_i,$ and $\+ C_i$ are pairwise disjoint subsets of $\+V$ and all distributions are understood to be induced by the same underlying SCM. Here $\+A_i$, $\+B_i$ and $\+C_i$ represent the measured variables, the intervened variables, and the conditioning variables, respectively. For missing data models, we require $\+X^* \cap (\+B_i \cup \+C_i) = \emptyset$ and $\+A_i \cap \+X = \emptyset$ for all $i=1,\ldots,m$, to ensure consistency with the intended role of proxy variables. Members of $\+X$ may belong to $\+B_i$ and $\+C_i$ because a variable that has missing values in some data sources may be intervened on or conditioned on in others.

For settings with multiple data sources, identifiability under the positivity condition, with and without the faithfulness assumption, is defined as follows:
\begin{definition}[Identifiability] \label{def:identifiability}
Let $\sG(\+V)$ be an ADMG and let $\+A_Q,\+B_Q,\+C_Q \subset \+V$ be disjoint sets such that $\+A_Q$ is nonempty. The query $Q=p(\+A_Q \cond \doo(\+B_Q), \+C_Q)$ is \emph{identifiable} from $(\sG, \sI)$ if
it is uniquely determined by $\sI$ among all SCMs that induce $\sG$ and fulfill the positivity condition. The query is \emph{faithfully identifiable with respect to} $\+W \subseteq \+V \setminus \+X^*$ from $(\sG, \sI)$ if it is uniquely determined by $\sI$ among all SCMs that induce $\sG$, fulfill the positivity condition, and are faithful to $\sG$ with respect to $\+W$. The query is \emph{faithfully identifiable} from $(\sG, \sI)$ if it is faithfully identifiable with respect to $\+V \setminus \+X^*$.
\end{definition}

The following corollary provides a way to prove nonidentifiability.
\begin{corollary} \label{cor:twomodels}
The query $Q=p(\+A_Q \cond \doo(\+B_Q), \+C_Q)$ is \emph{nonidentifiable} from $(\sG, \sI)$ if and only if there exist two SCMs $\sM_1$ and $\sM_2$ that induce $\sG$, fulfill the positivity condition, and agree on all input distributions $\sI_i \in \sI$ but disagree on $Q$ for some value assignment $\+A_Q=\+a$, $\+B_Q=\+b$ and $\+C_Q=\+c$.
If, in addition, it is required that the SCMs are faithful to $\sG$ with respect to $\+W \subseteq \+V \setminus \+X^*$, then $Q$ is \emph{faithfully nonidentifiable with respect to} $\+W$, and if the SCMs are required to be faithful to $\sG$, then $Q$ is \emph{faithfully nonidentifiable}.
\end{corollary}
If a query is proven to be nonidentifiable under the faithfulness assumption and the positivity condition, it will also be nonidentifiable in the general case where these properties are not required. However, this does not imply nonidentifiability in a case where a specific violation of positivity, such as a monotone missing data pattern \citep{tikka2024monotone}, is assumed.

Appendix~\ref{app:selfcensoring} illustrates Corollary~\ref{cor:twomodels} with a construction for the well-known case where the missingness of a variable depends on the variable itself, i.e., the graph has a self-censoring edge $X \ra R_X$ between $X$ and its response indicator, and $p(X)$ is not identifiable from the observed data law $p(X^*,R_X)$.

\section{Extending nonidentifiability constructions} \label{sec:extending}

In this section, we consider graphical operations that can be used to extend existing nonidentifiability constructions to new situations. We first consider the case where the constructions do not need to be faithful, then the case where faithfulness is required for the data variables, and finally the case where faithfulness is required for all variables. The proofs of the results of this section and Section~\ref{sec:applications}, together with the lemmas and definitions used in the proofs and some additional remarks, are given in Appendix~\ref{app:proofs}.

\subsection{Extensions without faithfulness requirement}

We consider the following operations that modify the graph and the input distributions.
\begin{definition}[Graphical extensions without faithfulness requirement] \label{def:operations}
Given query $Q=p(\+A_Q \cond \doo(\+B_Q),\+C_Q)$, ADMG $\sG=(\+O \cup \+X \cup \+R \cup \+X^*,\+E_{\ra},\+E_{\da})$ corresponding to a missing data model, and a set of input distributions $\sI = \{p(\+A_i \cond \doo(\+B_i),\+C_i)\}_{i = 1}^m$, an extended  ADMG  $\sG^+$ and a set of input distributions $\sI^+$ are obtained by any of the following operations:
\begin{enumerate}
\item Adding a permissible edge that does not create a cycle. Setting $\sI^+ = \sI$. \label{op:addedge}
\item Adding a vertex $Z$ into $\+O$ or $\+R$. Setting for all $i=1,\ldots,m$,  $\+A_i^+ = \+A_i \cup Z$, $\+B^+_i = \+B_i$ and $\+C^+_i = \+C_i$. \label{op:addvertex}
\item Assigning $R \in \+R$ with $\ch(R) \cap \+X^* = \emptyset$ as the response indicator $R_Z$ of $Z \in \+O$ by adding vertex $Z^* \in \+X^*$ (the proxy of $Z$) and edges $R \ra Z^*$ and $Z \ra Z^*$, and moving $Z$ from set $\+O$ to $\+X$. Setting $\+A^+_i=(\+A_i \cup Z^*) \setminus Z$ in all input distributions $i=1,\ldots,m$ where $Z,R_Z \in \+A_i$, setting $\+A^+_i=\+A_i \setminus Z$ in all input distributions where $Z \in \+A_i$ and $R_Z \notin \+A_i$ (an input distribution with $\+A^+_i = \emptyset$ is removed), and setting $\+B^+_i = \+B_i$ and $\+C^+_i = \+C_i$ for all $i=1,\ldots,m$. \label{op:proxy}
\item Replacing an edge $X \ra Y$ of $\sG$ with $Y \notin \+X^*$ by removing the edge $X \ra Y$, adding a mediator vertex $Z$, and adding edges $X \ra Z \ra Y$ and $Z \da Y$. If $X \in \+O \cup \+X$, then $Z \in \+O$, and if $X \in \+R$, then $Z \in \+R$. Setting $\+A^+_i =  \+A_i \cup Z$ in all input distributions $i=1,\ldots,m$ where $X \in \+A_i$ or $X^* \in \+A_i$,  and setting $\+B^+_i = \+B_i$ and $\+C^+_i = \+C_i$ for all $i=1,\ldots,m$. \label{op:replaceedge}
\item Replacing vertex $T \in \+O \setminus (\+A_Q \cup \+B_Q \cup \+C_Q)$ by a set of vertices $\+T \subset \+O$ in $\sG^+$ and their edges, provided that clustering $\+T$  in $\sG^+$ as $T$ produces $\sG$, and the clustering is identification invariant \citep{tabell2026clustering} for the identification of $Q$ from $\sI^+$.  Modifying the input distributions as follows: If $T \in \+A_i$ then $\+A^+_i = (\+A_i \setminus T ) \cup \+T$, if $T \in \+B_i$ then $\+B^+_i = (\+B_i \setminus T ) \cup \+T$, and if $T \in \+C_i$ then $\+C^+_i = (\+C_i \setminus T ) \cup \+T$, for all $i=1,\ldots,m$. \label{op:replacevertex}
\end{enumerate}
\end{definition}
Here identification invariance means that $Q$ is identifiable from $\sI^+$ in $\sG^+$ if and only if $Q$ is identifiable from $\sI$ in $\sG$, with identifiability as in Definition~\ref{def:identifiability}. Sufficient conditions for identification invariance have been presented for problems without missing data \citep{tikka2023clustering,tabell2026clustering,nykanen2026invariance}. For problems with missing data, identification invariance has to be verified separately.

If faithfulness is not required for nonidentifiability constructions, extensions based on Definition~\ref{def:operations} preserve nonidentifiability.
\newcommand{\stmtnonfaithful}{Assume that query $Q$ is nonidentifiable from $\sI$ in ADMG $\sG$. Let $\sG^+$ be an ADMG obtained from $\sG$ by sequential application of operations of Definition~\ref{def:operations} and let $\sI^+$ be obtained from $\sI$ by the corresponding modifications of the input distributions in Definition~\ref{def:operations}. Then $Q$ is nonidentifiable from $\sI^+$ in $\sG^+$.}
\begin{theorem} \label{thm:nonfaithful}
\stmtnonfaithful
\end{theorem}

\subsection{Extensions with faithfulness for the data variables} \label{sec:faithfuldata}

Theorem~\ref{thm:nonfaithful} does not apply when faithfulness is required because the constructions in the proof of the theorem violate faithfulness. It is a  nontrivial task to specify a nonidentifiability construction that preserves faithfulness because there are identification strategies \citep{pearl2010measurement,Kuroki_2014,Wang2018proxy,miao2024identification,Ghassami2025proximalmediators} that use the information provided by additional variables and edges and various completeness assumptions. Our approach is to duplicate the sets of possible values of data variables by combining the models in the original construction with a binary model that is faithful to the graph. In the duplicated model, a variable has an original coordinate that follows the original model and a binary coordinate that follows the binary model.

In this section, we consider the case where the positivity condition is required for all variables in $\+O \cup \+X \cup \+R$ but faithfulness is required only for the data variables $\+O \cup \+X$, i.e., the models are required to be faithful with respect to $\+O \cup \+X$ in the sense of Definition~\ref{def:faithfulness}.
The graph may have edges between members of $\+R$, and the input distributions may be conditioned on members of $\+R$.

The duplicated models defined in Appendix~\ref{app:proofsdata} allow us to turn models that prove nonidentifiability into models that prove nonidentifiability when faithfulness is required for the data variables. 
\newcommand{\stmtdatafaithful}{Let $\sG$ be an ADMG and let $\sI$ be a set of input distributions. Query $Q$ is nonidentifiable from $\sI$ in $\sG$ if and only if $Q$ is faithfully nonidentifiable with respect to $\+O \cup \+X$ from $\sI$ in $\sG$.}
\begin{theorem} \label{thm:datafaithful}
\stmtdatafaithful
\end{theorem}

Theorem~\ref{thm:datafaithful} has no conditions on the graph or on the input distributions. Theorem~\ref{thm:datafaithful} naturally applies to all data fusion problems without missing data. Combined with Theorem~\ref{thm:nonfaithful}, it shows that all operations of Definition~\ref{def:operations} can be used when faithfulness is required for the data variables.
\newcommand{\stmtcordatafaithful}{Assume that query $Q$ is nonidentifiable from $\sI$ in ADMG $\sG$. Let $\sG^+$ be an ADMG obtained from $\sG$ by sequential application of operations of Definition~\ref{def:operations} and let $\sI^+$ be obtained from $\sI$ by the corresponding modifications of the input distributions. Then $Q$ is faithfully nonidentifiable with respect to $\+O \cup \+X$ from $\sI^+$ in $\sG^+$, where $\+O$ and $\+X$ are the sets of data variables in $\sG^+$.}
\begin{corollary} \label{cor:datafaithful}
\stmtcordatafaithful
\end{corollary}
In Corollary~\ref{cor:datafaithful}, the nonidentifiability construction for the elementary structure does not need to be faithful; it suffices that the models fulfill the positivity condition.

\subsection{Extensions with faithfulness for all variables} \label{sec:faithfulall}

When faithfulness is also required for the members of $\+R$, the dependencies created by an extension must reach the members of $\+R$, which restricts the extension operations. 
When faithfulness is required for all variables, the operations of Definition~\ref{def:operations} are modified as follows.
\begin{definition}[Graphical extensions under faithfulness requirement] \label{def:faithfuloperations}
Given query $Q=p(\+A_Q \cond \doo(\+B_Q),\+C_Q)$, ADMG $\sG=(\+O \cup \+X \cup \+R \cup \+X^*,\+E_{\ra},\+E_{\da})$ and a set of input distributions $\sI = \{p(\+A_i \cond \doo(\+B_i),\+C_i)\}_{i = 1}^m$, a faithfully extended ADMG $\sG^+$ and a set of input distributions $\sI^+$ are obtained by operations~\ref{op:addedge}--\ref{op:replaceedge} of Definition~\ref{def:operations},  provided that in operation~\ref{op:replaceedge}, $X \in \+O \cup \+X$ when edge $X \ra Y$ is replaced, and condition (*) below holds in operations~\ref{op:addedge} and \ref{op:replaceedge}. 

In the condition, a member of $\+R$ is \emph{fixed} if it has a child in $\+R$ in $\sG^+$ or it is a conditioning variable in the input distributions $\sI^+$. The other members of $\+R$ are \emph{free}. Let $\sG^0 = \sG$ in operation~\ref{op:addedge}, and let $\sG^0$ be obtained from $\sG$ by adding the mediator $Z$ as an isolated vertex in operation~\ref{op:replaceedge}. The condition is:
\begin{enumerate}
\item[(*)] Every m-connection created by the operation also exists without the fixed members of $\+R$: if $\+A$, $\+B$ and $\+C$ are disjoint sets of vertices of $\sG^+$ other than proxies such that $\+A$ and $\+B$ are m-connected given $\+C$ in $\sG^+$ but m-separated by $\+C$ in $\sG^0$, then $\+A$ and $\+B$ remain m-connected given $\+C$ when the fixed members of $\+R$ and the proxies are deleted from $\sG^+$ and from $\+A$, $\+B$ and $\+C$. 
\end{enumerate}
\end{definition}

Extensions based on Definition~\ref{def:faithfuloperations} preserve nonidentifiability and faithfulness. 
\newcommand{\stmtfaithful}{Assume that query $Q$ is faithfully nonidentifiable from $\sI$ in ADMG $\sG$. Let $\sG^+$ and $\sI^+$ be obtained from $\sG$ and $\sI$ by sequential application of operations of Definition~\ref{def:faithfuloperations}.  Then $Q$ is faithfully nonidentifiable from $\sI^+$ in $\sG^+$.}
\begin{theorem} \label{thm:faithful}
\stmtfaithful
\end{theorem}

If the graph has no directed edges between members of $\+R$ and the input distributions are not conditioned on members of $\+R$, the original models do not need to be faithful.
\newcommand{\stmtfaithfulization}{Let $\sG$ be an ADMG where no member of $\+R$ has children in $\+R$, and let $\sI$ be a set of input distributions such that no member of $\+R$ is a conditioning variable in the input distributions. If query $Q$ is nonidentifiable from $\sI$ in $\sG$, then $Q$ is faithfully nonidentifiable from $\sI$ in $\sG$.}
\begin{corollary} \label{cor:faithfulization}
\stmtfaithfulization
\end{corollary}

\section{Applications} \label{sec:applications}

In this section, the results of Section~\ref{sec:extending} are used to prove nonidentifiability in illustrative examples. 

\subsection{Causal data fusion} \label{sec:appdatafusion}

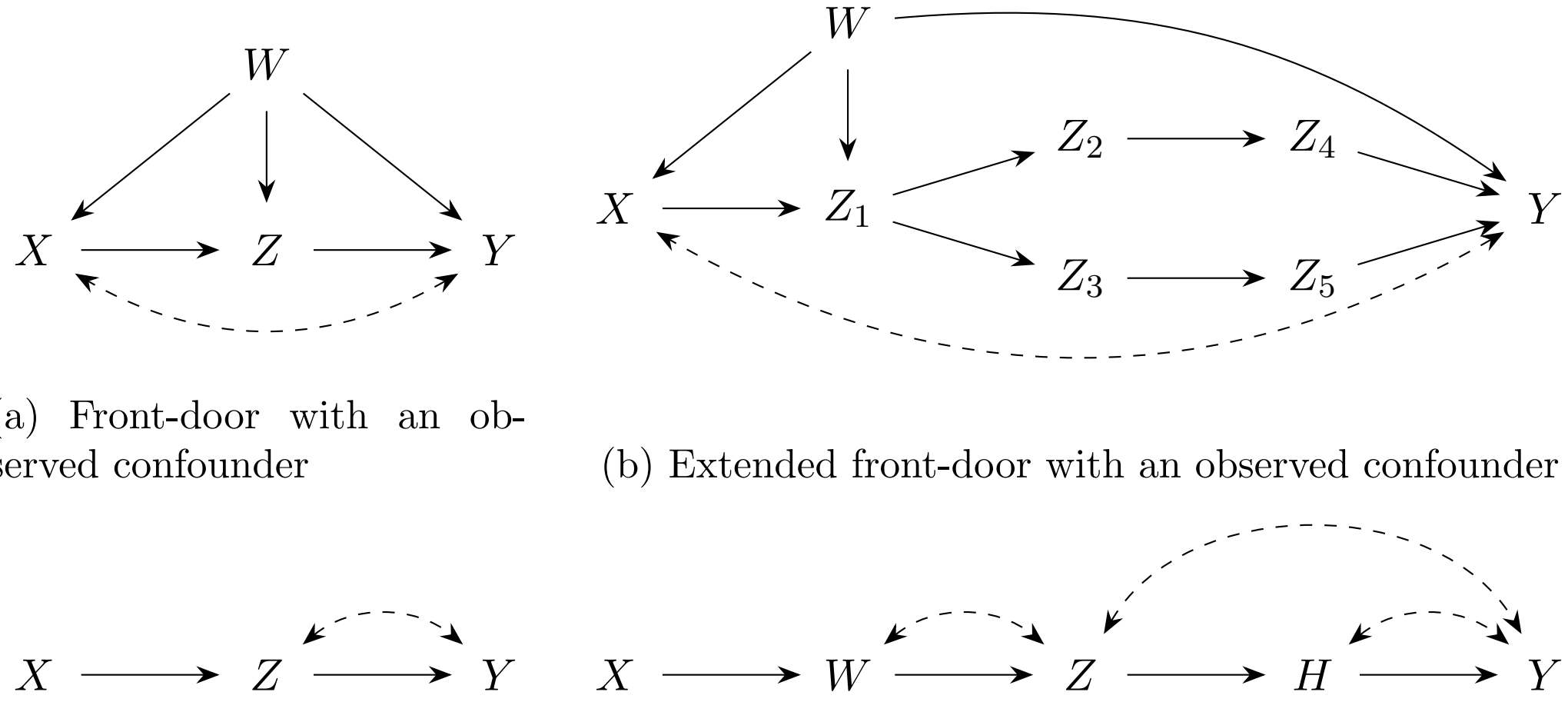
\begin{figure}
\begin{center}
  \begin{subfigure}{0.3\columnwidth}
 \begin{center}
    \begin{tikzpicture}[scale=2]
    \node [obs = {X}{X}] at (0,0) {};
    \node [obs = {Z}{Z}] at (1,0) {};
    \node [obs = {Y}{Y}] at (2,0) {};
    \node [obs = {W}{W}] at (1,0.8) {};
    \draw[->] (X) -- (Z);
    \draw[->] (Z) -- (Y);
    \draw[->] (W) -- (X);
    \draw[->] (W) -- (Z);
    \draw[->] (W) -- (Y);
	\draw[<->,dashed, bend left=30] (Y) to (X);
 \end{tikzpicture}
  \end{center}
  \caption{Front-door with an observed confounder}
  \label{fig:frontdoor}
  \end{subfigure}
 \begin{subfigure}{0.6\columnwidth}
 \begin{center}
    \begin{tikzpicture}[scale=2]
    \node [obs = {X}{X}] at (0,0) {};
    \node [obs = {Z_1}{Z_1}] at (1,0) {};
    \node [obs = {Z_2}{Z_2}] at (2,0.3) {};
    \node [obs = {Z_3}{Z_3}] at (2,-0.3) {};
    \node [obs = {Z_4}{Z_4}] at (3,0.3) {};
    \node [obs = {Z_5}{Z_5}] at (3,-0.3) {};
    \node [obs = {Y}{Y}] at (4,0) {};
    \node [obs = {W}{W}] at (1,0.8) {};
    \draw[->] (X) -- (Z_1);
    \draw[->] (Z_1) -- (Z_2);
    \draw[->] (Z_1) -- (Z_3);
    \draw[->] (Z_2) -- (Z_4);
    \draw[->] (Z_3) -- (Z_5);
    \draw[->] (Z_4) -- (Y);
    \draw[->] (Z_5) -- (Y);
    \draw[->] (W) -- (X);
    \draw[->] (W) -- (Z_1);
    \draw[->,bend left=20] (W) to (Y);
	\draw[<->,dashed, bend left=30] (Y) to (X);
 \end{tikzpicture}
  \end{center}
  \caption{Extended front-door with an observed confounder}
  \label{fig:extendedfrontdoor}
  \end{subfigure}

 \begin{subfigure}{0.3\columnwidth}
 \begin{center}
    \begin{tikzpicture}[scale=2]
    \node [obs = {X}{X}] at (0,0) {};
    \node [obs = {Z}{Z}] at (1,0) {};
    \node [obs = {Y}{Y}] at (2,0) {};
    \draw[->] (X) -- (Z);
    \draw[->] (Z) -- (Y);
	\draw[<->,dashed, bend left=40] (Z) to (Y);
 \end{tikzpicture}
  \end{center}
  \caption{Post-confounded mediator}
  \label{fig:postconfounded}
  \end{subfigure}
  \begin{subfigure}{0.6\columnwidth}
 \begin{center}
    \begin{tikzpicture}[scale=2]
    \node [obs = {X}{X}] at (0,0) {};
    \node [obs = {W}{W}] at (1,0) {};
    \node [obs = {Z}{Z}] at (2,0) {};
    \node [obs = {H}{H}] at (3,0) {};
    \node [obs = {Y}{Y}] at (4,0) {};
    \draw[->] (X) -- (W);
    \draw[->] (W) -- (Z);
    \draw[->] (Z) -- (H);
    \draw[->] (H) -- (Y);
	\draw[<->,dashed, bend left=20,out=60,in=120] (Z) to (Y);
	\draw[<->,dashed, bend left=40] (W) to (Z);
	\draw[<->,dashed, bend left=40] (H) to (Y);
 \end{tikzpicture}
  \end{center}
  \caption{Extended post-confounded mediator}
  \label{fig:extendedpostconfounded}
  \end{subfigure}
\end{center}
\caption{Examples of nonidentifiable data fusion problems without missing data. Graph (b) is obtained from graph (a) by replacing vertex $Z$ by the transit cluster $\{Z_1,Z_2,Z_3,Z_4,Z_5\}$. Graph (d) is obtained from graph (c) by replacing edges $X \ra Z$ and $Z \ra Y$.}
\label{fig:datafusion}
\end{figure}

The data fusion problems of Figure~\ref{fig:datafusion} do not include missing data or binary variables in $\+R$, i.e., all variables belong to $\+O$. 

Figure~\ref{fig:frontdoor} shows a graph where the causal effect of $X$ on $Y$ is mediated by $Z$ and there is an observed confounder $W$. The construction by \citet{karvanen2021dosearch} shows that the causal effect $p(Y \cond \doo(X))$ is not identifiable from $\sI = \{p(Z \cond \doo(X),W), p(Y \cond \doo(Z),W) \}$. Figure~\ref{fig:extendedfrontdoor} shows an extended graph where vertex $Z$ has been replaced by the transit cluster $\+T=\{Z_1,Z_2,Z_3,Z_4,Z_5\}$ using operation~\ref{op:replacevertex} of Definition~\ref{def:operations}. Clustering $\+T$ as $Z$ produces the graph of Figure~\ref{fig:frontdoor}, and the modified input distributions are $\sI^+ = \{p(Z_1,\ldots,Z_5 \cond \doo(X),W),$ $p(Y \cond \doo(Z_1,\ldots,Z_5),W) \}$. This clustering is identification invariant for $p(Y \cond \doo(X))$ \citep{tabell2026clustering}. By Theorem~\ref{thm:nonfaithful}, $p(Y \cond \doo(X))$ is not identifiable from $\sI^+$ in the graph of Figure~\ref{fig:extendedfrontdoor}, and by Corollary~\ref{cor:datafaithful}, it is faithfully nonidentifiable. This conclusion does not require that the construction of \citet{karvanen2021dosearch} is faithful, and in fact, it is not. 

Figure~\ref{fig:postconfounded} shows a graph where the causal effect of $X$ on $Y$ is mediated by $Z$ and there is a confounder between $Z$ and $Y$. The constructions by \citet{karvanen2021dosearch} show that the causal effect $p(Y \cond \doo(X))$ is not identifiable from any of the following sets of input distributions: $\sI_1 = \{  p(X,Z), p(Y \cond \doo(Z))\}$, $\sI_2 = \{  p(Z \cond \doo(X)),p(Z,Y) \}$ and $\sI_3 = \{  p(Z \cond \doo(X)),p(Y \cond \doo(Z))\}$. Applying the edge replacement of operation~\ref{op:replaceedge} of Definition~\ref{def:operations} to $X \ra Z$ introduces the mediator $W$, and applying it to $Z \ra Y$ introduces the mediator $H$, resulting in the graph of Figure~\ref{fig:extendedpostconfounded}. A mediator is added to the input distributions where the parent of the replaced edge is a measured variable, i.e., $W$ is added where $X$ is measured and $H$ where $Z$ is measured. By Theorem~\ref{thm:nonfaithful} and Corollary~\ref{cor:datafaithful}, the causal effect $p(Y \cond \doo(X))$ is faithfully nonidentifiable in the extended graph from any of the following sets of input distributions: $\sI^+_1 = \{  p(X,W,Z,H), p(Y \cond \doo(Z))\}$, $\sI^+_2 = \{  p(Z,H \cond \doo(X)),p(Z,Y,H) \}$ and $\sI^+_3 = \{  p(Z,H \cond \doo(X)),p(Y \cond \doo(Z))\}$. 

\subsection{Missing data} \label{sec:appmissingdata}

In the problems of this subsection, the input distribution is the observed data law $p(\+O,\+X^*,\+R)$, and the query is the target law $p(\+O,\+X)$ or one of its marginal distributions. 
The graphical conditions for nonidentifiability are formulated using the following structure.
\begin{definition}[Post-confounded path] \label{def:postconfoundedpath}
Let $\sG$ be the ADMG of a missing data model. A directed path $V_1 \ra V_2 \ra \cdots \ra V_K$, $K \geq 2$, in $\sG$ is a \emph{post-confounded path} from $V_1$ to $V_K$ if $\sG$ contains the edges $V_{k-1} \da V_k$ for $k=3,\ldots,K$, and the vertices $V_2,\ldots,V_{K-1}$ belong to $\+O \cup \+X$ if $V_1 \in \+O \cup \+X$ and to $\+R$ if $V_1 \in \+R$.
\end{definition}
Starting from edge $V_1 \ra V_K$ and repeatedly replacing the first edge of the resulting path by operation~\ref{op:replaceedge} of Definition~\ref{def:operations} produces a post-confounded path from $V_1$ to $V_K$.

\begin{definition}[Extended self-censoring structure] \label{def:extendedselfcensoring}
Graph $\sG$ has an \emph{extended self-censoring structure} for $X \in \+X$ if it contains a post-confounded path from $X$ to $R_X$.
\end{definition}
For $K=2$, the extended self-censoring structure is the self-censoring edge $X \ra R_X$. For $K \geq 3$, the post-confounded path $X=V_1 \ra \cdots \ra V_K=R_X$ and the edges $V_{k-1} \da V_k$ contain the path $X \ra V_2 \da V_3 \da \cdots \da V_{K-1} \da R_X$ whose intermediate vertices are all colliders. Such a path is a colluding path, which is known to prevent the identification of the full law \citep{pmlr-v119-nabi20a}. A colluding path does not necessarily prevent the identification of the target law \citep{pmlr-v119-nabi20a}, but an extended self-censoring structure does, as shown next.
\newcommand{\stmtselfcensoring}{Let $\sG$ be the ADMG of a missing data model that has an extended self-censoring structure for $X$. Then $p(X)$ is faithfully nonidentifiable with respect to $\+O \cup \+X$ from the observed data law $p(\+O,\+X^*,\+R)$ in $\sG$. If, in addition, no member of $\+R$ has children in $\+R$, then $p(X)$ is faithfully nonidentifiable from $p(\+O,\+X^*,\+R)$ in $\sG$.}
\begin{corollary} \label{cor:selfcensoring}
\stmtselfcensoring
\end{corollary}

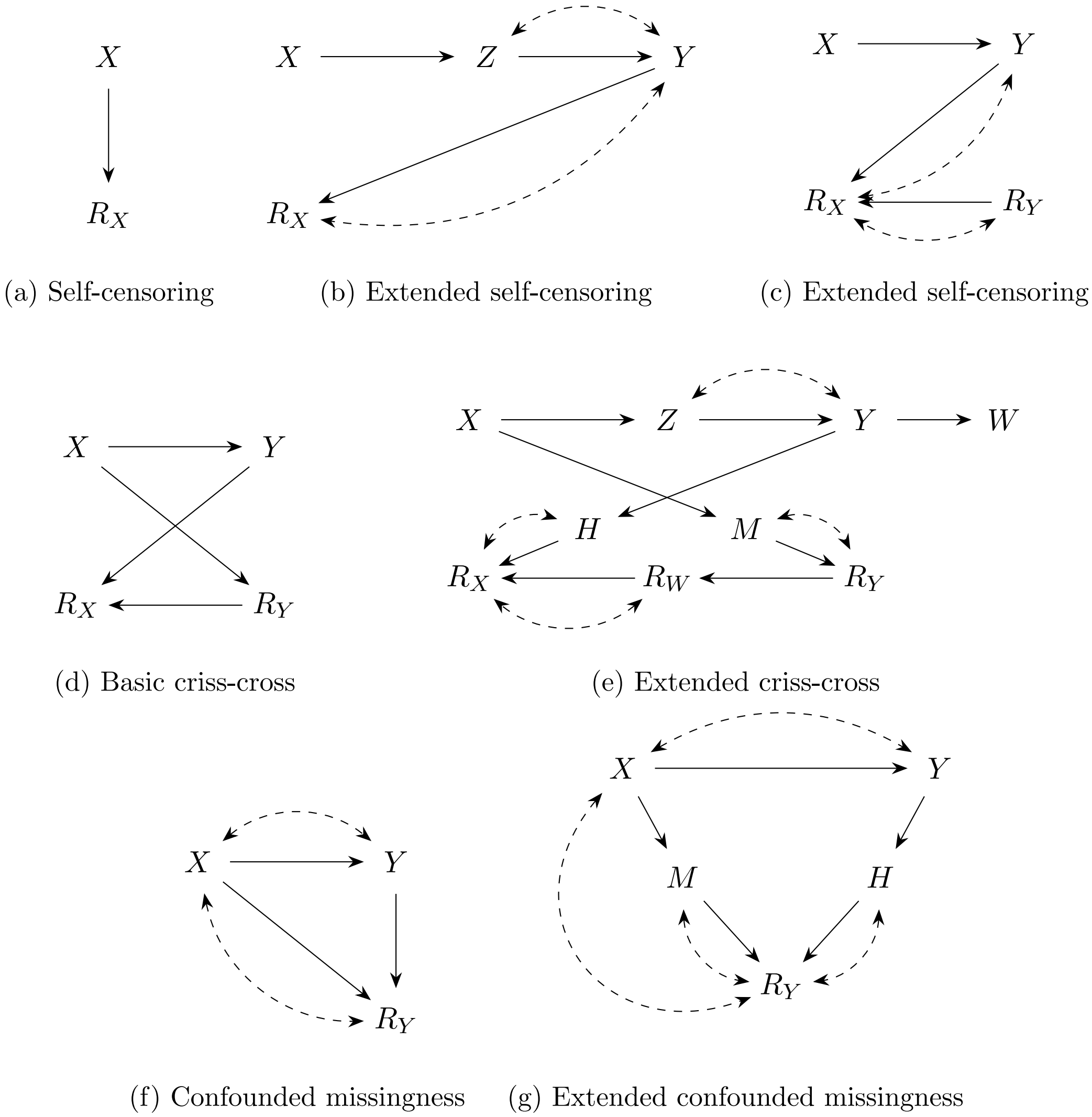
\begin{figure}
\begin{center}
 \begin{subfigure}{0.2\columnwidth}
 \begin{center}
    \begin{tikzpicture}[scale=2.5]
    \node [obs = {X}{X}] at (0,1) {};
    \node [obs1 = {R_X}] at (0,0.2) {};
    \draw[->] (X) -- (R_X);
	 \end{tikzpicture}
  \end{center}
  \caption{Self-censoring}
  \label{fig:selfcensoring}
 \end{subfigure}
   \begin{subfigure}{0.4\columnwidth}
 \begin{center}
    \begin{tikzpicture}[scale=2.5]
    \node [obs = {X}{X}] at (0,1) {};
    \node [obs = {Z}{Z}] at (1,1) {};
    \node [obs = {Y}{Y}] at (2,1) {};
    \node [obs1 = {R_X}] at (0,0.2) {};
    \draw[->] (X) -- (Z);
    \draw[->] (Z) -- (Y);
    \draw[->] (Y) -- (R_X);
    \draw[<->,dashed, bend left=40] (Z) to (Y);
    \draw[<->,dashed, bend left=30] (Y) to (R_X);
	 \end{tikzpicture}
  \end{center}
  \caption{Extended self-censoring}
  \label{fig:extendedselfcensoring1}
 \end{subfigure}
     \begin{subfigure}{0.3\columnwidth}
 \begin{center}
    \begin{tikzpicture}[scale=2.5]
    \node [obs = {X}{X}] at (0,1) {};
    \node [obs = {Y}{Y}] at (1,1) {};
    \node [obs1 = {R_X}] at (0,0.2) {};
    \node [obs1 = {R_Y}] at (1,0.2) {};
    \draw[->] (X) -- (Y);
    \draw[->] (Y) -- (R_X);
    \draw[->] (R_Y) -- (R_X);
    \draw[<->,dashed, bend left=30] (Y) to (R_X);
    \draw[<->,dashed, bend left=30] (R_Y) to (R_X);
	 \end{tikzpicture}
  \end{center}
  \caption{Extended self-censoring}
  \label{fig:extendedselfcensoring2}
 \end{subfigure}

 \begin{subfigure}{0.3\columnwidth}
 \begin{center}
    \begin{tikzpicture}[scale=2.5]
    \node [obs = {X}{X}] at (0,1) {};
    \node [obs = {Y}{Y}] at (1,1) {};
    \node [obs1 = {R_X}] at (0,0.2) {};
    \node [obs1 = {R_Y}] at (1,0.2) {};
    \draw[->] (X) -- (Y);
    \draw[->] (Y) -- (R_X);
    \draw[->] (X) -- (R_Y);
    \draw[->] (R_Y) -- (R_X);
	 \end{tikzpicture}
  \end{center}
  \caption{Basic criss-cross}
  \label{fig:crisscross}
 \end{subfigure}
  \begin{subfigure}{0.6\columnwidth}
 \begin{center}
    \begin{tikzpicture}[scale=2.5]
    \node [obs = {X}{X}] at (0,1) {};
    \node [obs = {Z}{Z}] at (1,1) {};
    \node [obs = {Y}{Y}] at (2,1) {};
    \node [obs = {W}{W}] at (2.7,1) {};
    \node [obs = {H}{H}] at (0.6,0.45) {};
    \node [obs = {M}{M}] at (1.4,0.45) {};
     \node [draw=none] at (1.4,1.5) {};
    \node [obs1 = {R_X}] at (0,0.2) {};
     \node [obs1 = {R_W}] at (1,0.2) {};
    \node [obs1 = {R_Y}] at (2,0.2) {};
    \draw[->] (Y) -- (W);
    \draw[->] (X) -- (Z);
    \draw[->] (Z) -- (Y);
    \draw[->] (Y) -- (H);
    \draw[->] (H) -- (R_X);
    \draw[->] (X) -- (M);
    \draw[->] (M) -- (R_Y);
    \draw[->] (R_Y) -- (R_W);
    \draw[->] (R_W) -- (R_X);
    \draw[<->,dashed, bend left=40] (Z) to (Y);
    \draw[<->,dashed, bend left=40] (R_X) to (H);
    \draw[<->,dashed, bend left=40] (M) to (R_Y);
    \draw[<->,dashed, bend left=40] (R_W) to (R_X);
	 \end{tikzpicture}
  \end{center}
    \caption{Extended criss-cross}
  \label{fig:extendedcrisscross}
 \end{subfigure}

 \begin{subfigure}{0.3\columnwidth}
 \begin{center}
    \begin{tikzpicture}[scale=2.5]
    \node [obs = {X}{X}] at (0,1) {};
    \node [obs = {Y}{Y}] at (1,1) {};
    \node [obs1 = {R_Y}] at (1,0.2) {};
    \draw[->] (X) -- (Y);
    \draw[->] (X) -- (R_Y);
    \draw[->] (Y) -- (R_Y);
    \draw[<->,dashed, bend left=40] (X) to (Y);
    \draw[<->,dashed, bend right=40] (X) to (R_Y);
	 \end{tikzpicture}
  \end{center}
  \caption{Confounded missingness}
  \label{fig:fusionmissing}
 \end{subfigure}
 \begin{subfigure}{0.4\columnwidth}
 \begin{center}
    \begin{tikzpicture}[scale=2.5]
    \node [obs = {X}{X}] at (0,1) {};
    \node [obs = {Y}{Y}] at (1.6,1) {};
    \node [obs = {M}{M}] at (0.3,0.45) {};
    \node [obs = {H}{H}] at (1.3,0.45) {};
    \node [obs1 = {R_Y}] at (0.8,-0.1) {};
    \draw[->] (X) -- (Y);
    \draw[->] (X) -- (M);
    \draw[->] (M) -- (R_Y);
    \draw[->] (Y) -- (H);
    \draw[->] (H) -- (R_Y);
    \draw[<->,dashed, bend left=30] (X) to (Y);
    \draw[<->,dashed, bend right=40] (M) to (R_Y);
    \draw[<->,dashed, bend left=40] (H) to (R_Y);
    \draw[<->,dashed, out=-130, in=200, looseness=1.6] (X) to (R_Y);
	 \end{tikzpicture}
  \end{center}
  \caption{Extended confounded missingness}
  \label{fig:extendedfusionmissing}
 \end{subfigure}
\end{center}
\caption{Examples of nonidentifiable missing data problems. The self-censoring edge of panel (a) is extended in panels (b) and (c), and the criss-cross structure of panel (d) is extended in panel (e); in these graphs, the target law is not identifiable from the observed data law. Panel (f) shows a data fusion problem with a missing outcome, which is extended in panel (g). Proxy variables are not displayed.}
\label{fig:missingdata}
\end{figure}

Figures~\ref{fig:extendedselfcensoring1} and \ref{fig:extendedselfcensoring2} show two extended self-censoring structures. The graph of Figure~\ref{fig:extendedselfcensoring1} is obtained from the graph of Figure~\ref{fig:selfcensoring} by replacing edge $X \ra R_X$ by $X \ra Y \ra R_X$ and $Y \da R_X$, and then edge $X \ra Y$ by $X \ra Z \ra Y$ and $Z \da Y$. The path $X \ra Z \ra Y \ra R_X$ is a post-confounded path from $X$ to $R_X$. As no member of $\+R$ has children in $\+R$, Corollary~\ref{cor:selfcensoring} shows that $p(X)$ is faithfully nonidentifiable from $p(X^*,Z,Y,R_X)$.

The graph of Figure~\ref{fig:extendedselfcensoring2} has an edge between response indicators. It is obtained from the graph of Figure~\ref{fig:selfcensoring} by replacing edge $X \ra R_X$ by $X \ra Y \ra R_X$ and $Y \da R_X$, adding vertex $R_Y$, assigning $R_Y$ as the response indicator of $Y$, and adding edges $R_Y \da R_X$ and $R_Y \ra R_X$ in this order. By Corollary~\ref{cor:selfcensoring}, $p(X)$ is faithfully nonidentifiable with respect to $\+O \cup \+X=\{X,Y\}$ from $p(X^*,Y^*,R_X,R_Y)$. Corollary~\ref{cor:faithfulization} does not apply to this graph because $R_Y$ has the child $R_X$ in $\+R$, and we use Theorem~\ref{thm:faithful} instead. Before the last operation, no member of $\+R$ has children in $\+R$, and $p(X)$ is faithfully nonidentifiable by Corollary~\ref{cor:selfcensoring}. Adding edge $R_Y \ra R_X$ by operation~\ref{op:addedge} of Definition~\ref{def:faithfuloperations} makes $R_Y$ fixed. Condition (*) holds because $R_Y$ has no parents and its only edge other than the edge to its proxy is $R_Y \da R_X$. Therefore, adding $R_Y \ra R_X$ does not change m-separation between the vertices other than proxies. By Theorem~\ref{thm:faithful}, $p(X)$ is faithfully nonidentifiable from $p(X^*,Y^*,R_X,R_Y)$.

Next we extend the criss-cross structure, which is known to prevent the identification of the target law \citep{nabi2023testability}. A graph contains a criss-cross structure for $X$ and $Y$ if it has edges $X \ra R_Y$, $Y \ra R_X$, either $X \ra Y$ or $Y \ra X$, and either $R_X \ra R_Y$ or $R_Y \ra R_X$. Appendix~\ref{app:crisscross} gives constructions that cover all these orientations. The extended criss-cross structure is obtained by replacing the four edges by post-confounded paths.
\begin{definition}[Extended criss-cross structure] \label{def:extendedcrisscross}
Graph $\sG$ has an \emph{extended criss-cross structure} for $X, Y \in \+X$ if it contains four post-confounded paths: from $X$ to $Y$ or from $Y$ to $X$, from $X$ to $R_Y$, from $Y$ to $R_X$, and from $R_X$ to $R_Y$ or from $R_Y$ to $R_X$, such that no vertex is an intermediate vertex of two of these post-confounded paths and neither $X$ nor $Y$ is an intermediate vertex of them.
\end{definition}
\newcommand{\stmtcrisscross}{Let $\sG$ be the ADMG of a missing data model that has an extended criss-cross structure for $X$ and $Y$. Then $p(X,Y)$ is faithfully nonidentifiable with respect to $\+O \cup \+X$ from the observed data law $p(\+O,\+X^*,\+R)$ in $\sG$.}
\begin{corollary} \label{cor:crisscross}
\stmtcrisscross
\end{corollary}

The target law is not identifiable if any of its marginal distributions is not identifiable, and the same holds for faithful nonidentifiability. Corollaries~\ref{cor:selfcensoring} and \ref{cor:crisscross} therefore lead to the following graphical criterion.
\begin{corollary} \label{cor:targetlaw}
Let $\sG$ be the ADMG of a missing data model. If $\sG$ has an extended self-censoring structure or an extended criss-cross structure, the target law is faithfully nonidentifiable with respect to $\+O \cup \+X$ from the observed data law.
\end{corollary}

The graph in Figure~\ref{fig:extendedcrisscross} is obtained from the graph of Figure~\ref{fig:crisscross} by applying the edge replacement to the four edges between $X$, $Y$, $R_X$ and $R_Y$, adding vertex $W$, assigning the mediator $R_W$ of edge $R_Y \ra R_X$ as the response indicator of $W$, and finally adding edge $Y \ra W$. Consequently, the graph has an extended criss-cross structure for $X$ and $Y$. By Corollary~\ref{cor:targetlaw}, the target law $p(X,Y,W,Z,M,H)$ is not identifiable from the observed data law $p(X^*,Y^*,W^*,Z,M,H,R_X,R_Y,R_W)$, and this also holds when faithfulness is required for the data variables. It was found using Do-search \citep{dosearch} that the target law $p(X,Y,W,Z,M,H)$ is identifiable in the graph of Figure~\ref{fig:extendedcrisscross} if any of the bidirected edges is removed from the graph. Thus, the bidirected edges cannot be omitted from Definition~\ref{def:extendedcrisscross}.

The results of Section~\ref{sec:faithfulall} do not cover the graph of Figure~\ref{fig:extendedcrisscross} when faithfulness is required for all variables. Members $R_Y$ and $R_W$ have children in $\+R$, so Corollary~\ref{cor:faithfulization} is not applicable, and the replacement of edge $R_Y \ra R_X$ is not an operation of Definition~\ref{def:faithfuloperations}.

\subsection{Data fusion with missing data} \label{sec:appfusionmissing}

Finally, we consider a problem that has both several data sources and missing data, and where the nonidentifiability is caused by the missing data. The effect of a treatment $X$ on an outcome $Y$ is studied in a randomized trial and in an observational study, and the outcome has missing values in both studies. The input distributions are the observed data laws of the two studies, $\sI = \{p(X,Y^*,R_Y), p(Y^*,R_Y \cond \doo(X))\}$. The graph of Figure~\ref{fig:fusionmissing} represents the assumptions: the treatment and the outcome have unobserved common causes ($X \da Y$), the missingness of the outcome depends on the treatment and on the outcome itself ($X \ra R_Y$ and $Y \ra R_Y$), and the treatment and the missingness have unobserved common causes ($X \da R_Y$). 
With missing data, $p(Y \cond \doo(X))$ is not identifiable from $\sI$, as shown by the construction in Appendix~\ref{app:fusionmissing}. 

The graph of Figure~\ref{fig:extendedfusionmissing} is obtained from the graph of Figure~\ref{fig:fusionmissing} by replacing edge $X \ra R_Y$ by $X \ra M \ra R_Y$ and $M \da R_Y$, and edge $Y \ra R_Y$ by $Y \ra H \ra R_Y$ and $H \da R_Y$ (operation~\ref{op:replaceedge} of Definition~\ref{def:operations}). 
By Theorem~\ref{thm:nonfaithful}, $p(Y \cond \doo(X))$ is not identifiable from $\sI^+ = \{p(X,M,Y^*,H,R_Y), p(Y^*,H,R_Y \cond \doo(X))\}$ in the graph of Figure~\ref{fig:extendedfusionmissing}, although it would be identifiable from the trial without missing data. By Corollary~\ref{cor:datafaithful}, $p(Y \cond \doo(X))$ is faithfully nonidentifiable with respect to $\+O \cup \+X$ in both graphs. Because no member of $\+R$ has children in $\+R$ and the input distributions are not conditioned on members of $\+R$, Corollary~\ref{cor:faithfulization} shows that $p(Y \cond \doo(X))$ is faithfully nonidentifiable in both graphs.

\section{Conclusion}
The presented results simplify proofs of nonidentifiability by raising the level of abstraction at which nonidentifiability constructions are developed. Rather than constructing a new pair of witness models for each graphical structure, one can extend existing constructions by adding or replacing vertices and edges under suitable conditions. Faithfulness with respect to the data variables can be achieved even if the elementary constructions are not faithful. To ensure broad applicability of the results, we considered the general identification problem in which multiple observational or experimental data sources and missing data may be present. Other extension operations may become available when restrictions are imposed on the graph, the input distributions, or the query. 

\section*{Statement on AI use}
Claude Opus 5.5 (Anthropic) was used to develop and draft some definitions, results and proofs, especially the constructions of  Appendices~\ref{app:constructions} and \ref{app:proofs}, and to proofread the manuscript. The author critically evaluated all AI-generated content, and takes full responsibility for the final manuscript.

\section*{Acknowledgement}
The work was supported by the Research Council of Finland (grant no. 368935).

\bibliographystyle{apalike}
\bibliography{bibliography}

\appendix

\section{Nonidentifiability constructions} \label{app:constructions}

This appendix presents the elementary constructions used in Section~\ref{sec:applications}.

\subsection{Self-censoring} \label{app:selfcensoring}

Consider the self-censoring edge $X \ra R_X$ of Figure~\ref{fig:selfcensoring} with binary $X$. Let $\theta=p(X=1)$, $\psi_1=p(R_X=1 \cond X=1)$ and $\psi_0=p(R_X=1 \cond X=0)$. The observed data law is determined by $q_1=p(X^*=1)=\theta\psi_1$ and $q_0=p(X^*=0)=(1-\theta)\psi_0$ because $p(X^*=\NA)=1-q_1-q_0$. There are three unknown parameters and two equalities, and when $\theta$ is fixed, the equalities can be solved for $\psi_1$ and $\psi_0$. However, stating that the number of unknown parameters exceeds the number of equations is not a sufficient proof of nonidentifiability because the value of $\theta$ must be such that $0 < \psi_1 < 1$ and $0 < \psi_0 < 1$. These kinds of constraints, together with the nonlinear nature of the equalities, make the creation of constructions complicated in multivariate settings. Table~\ref{tab:selfcensoring} gives two models that agree on the observed data law but disagree on $p(X=1)$. The models fulfill the positivity condition because $p(X=x,R_X=r)>0$ for every $(x,r) \in \{0,1\}^2$, and they are faithful because $\psi_1 \neq \psi_0$.

\begin{table}
\begin{small}
\begin{center}
\begin{tabular}{lcc}
\toprule
 & $\sM_1$ & $\sM_2$ \\
\midrule
$\theta=p(X=1)$ & $1/2$ & $3/5$ \\
$\psi_1=p(R_X=1 \cond X=1)$ & $4/5$ & $2/3$ \\
$\psi_0=p(R_X=1 \cond X=0)$ & $3/5$ & $3/4$ \\
\midrule
$p(X^*=1)$ & $2/5$ & $2/5$ \\
$p(X^*=0)$ & $3/10$ & $3/10$ \\
$p(X^*=\NA)$ & $3/10$ & $3/10$ \\
\midrule
$p(X=1)$ & $1/2$ & $3/5$ \\
\bottomrule
\end{tabular}
\end{center}
\caption{Construction for the self-censoring edge $X \ra R_X$ of Figure~\ref{fig:selfcensoring}: parameters (top), observed data law (middle) and query (bottom).}
\label{tab:selfcensoring}
\end{small}
\end{table}

\subsection{Criss-cross structure} \label{app:crisscross}

\citet{nabi2023testability} showed that the criss-cross structure prevents the identification of the target law. Table~\ref{tab:crisscross} gives constructions for both orientations of the edge between $R_X$ and $R_Y$ when the edge between $X$ and $Y$ is $X \ra Y$; the orientations with $Y \ra X$ are obtained by interchanging $X$ and $Y$. Panel (a) has the orientation of Figure~\ref{fig:crisscross}, i.e., edges $X \ra Y$, $X \ra R_Y$, $Y \ra R_X$ and $R_Y \ra R_X$, and panel (b) has edge $R_X \ra R_Y$ instead of $R_Y \ra R_X$. In both panels, the models fulfill the positivity condition and agree on the observed data law $p(X^*,Y^*,R_X,R_Y)$ but disagree on the target law $p(X,Y)$.

\begin{table}
\begin{small}
\begin{center}
\begin{subtable}{0.48\textwidth}
\begin{center}
\begin{tabular}{lcc}
\toprule
 & $\sM_1$ & $\sM_2$ \\
\midrule
$p(X=1)$ & $1/2$ & $2/5$ \\
$p(Y=1 \cond X=0)$ & $1/4$ & $1/4$ \\
$p(Y=1 \cond X=1)$ & $2/3$ & $2/3$ \\
$p(R_Y=1 \cond X=0)$ & $3/5$ & $1/2$ \\
$p(R_Y=1 \cond X=1)$ & $1/5$ & $1/4$ \\
$p(R_X=1 \cond Y=0,R_Y=1)$ & $1/2$ & $1/2$ \\
$p(R_X=1 \cond Y=1,R_Y=1)$ & $3/4$ & $3/4$ \\
$p(R_X=1 \cond Y=0,R_Y=0)$ & $3/4$ & $1/3$ \\
$p(R_X=1 \cond Y=1,R_Y=0)$ & $1/4$ & $2/3$ \\
\midrule
$q(0,0,1,1)$ & $9/80$ & $9/80$ \\
$q(0,1,1,1)$ & $9/160$ & $9/160$ \\
$q(1,0,1,1)$ & $1/60$ & $1/60$ \\
$q(1,1,1,1)$ & $1/20$ & $1/20$ \\
$q(0,\NA,1,0)$ & $1/8$ & $1/8$ \\
$q(1,\NA,1,0)$ & $1/6$ & $1/6$ \\
$q(\NA,0,0,1)$ & $31/240$ & $31/240$ \\
$q(\NA,1,0,1)$ & $17/480$ & $17/480$ \\
$q(\NA,\NA,0,0)$ & $37/120$ & $37/120$ \\
\midrule
$p(X=0,Y=0)$ & $3/8$ & $9/20$ \\
$p(X=0,Y=1)$ & $1/8$ & $3/20$ \\
$p(X=1,Y=0)$ & $1/6$ & $2/15$ \\
$p(X=1,Y=1)$ & $1/3$ & $4/15$ \\
\bottomrule
\end{tabular}
\end{center}
\caption{Edge $R_Y \ra R_X$}
\label{tab:crisscrossa}
\end{subtable}
\hfill
\begin{subtable}{0.48\textwidth}
\begin{center}
\begin{tabular}{lcc}
\toprule
 & $\sM_1$ & $\sM_2$ \\
\midrule
$p(X=1)$ & $1/2$ & $7/12$ \\
$p(Y=1 \cond X=0)$ & $1/4$ & $2/5$ \\
$p(Y=1 \cond X=1)$ & $3/4$ & $6/7$ \\
$p(R_X=1 \cond Y=0)$ & $1/3$ & $1/2$ \\
$p(R_X=1 \cond Y=1)$ & $1/2$ & $3/8$ \\
$p(R_Y=1 \cond X=0,R_X=1)$ & $1/3$ & $1/3$ \\
$p(R_Y=1 \cond X=1,R_X=1)$ & $2/3$ & $2/3$ \\
$p(R_Y=1 \cond X=0,R_X=0)$ & $1/4$ & $15/16$ \\
$p(R_Y=1 \cond X=1,R_X=0)$ & $3/4$ & $3/16$ \\
\midrule
$q(0,0,1,1)$ & $1/24$ & $1/24$ \\
$q(0,1,1,1)$ & $1/48$ & $1/48$ \\
$q(1,0,1,1)$ & $1/36$ & $1/36$ \\
$q(1,1,1,1)$ & $1/8$ & $1/8$ \\
$q(0,\NA,1,0)$ & $1/8$ & $1/8$ \\
$q(1,\NA,1,0)$ & $11/144$ & $11/144$ \\
$q(\NA,0,0,1)$ & $1/8$ & $1/8$ \\
$q(\NA,1,0,1)$ & $5/32$ & $5/32$ \\
$q(\NA,\NA,0,0)$ & $29/96$ & $29/96$ \\
\midrule
$p(X=0,Y=0)$ & $3/8$ & $1/4$ \\
$p(X=0,Y=1)$ & $1/8$ & $1/6$ \\
$p(X=1,Y=0)$ & $1/8$ & $1/12$ \\
$p(X=1,Y=1)$ & $3/8$ & $1/2$ \\
\bottomrule
\end{tabular}
\end{center}
\caption{Edge $R_X \ra R_Y$}
\label{tab:crisscrossb}
\end{subtable}
\end{center}
\caption{Constructions for the criss-cross structure with edges $X \ra Y$, $X \ra R_Y$ and $Y \ra R_X$: parameters (top), observed data law (middle) and target law (bottom). Here $q(x,y,r_X,r_Y)=p(X^*=x,Y^*=y,R_X=r_X,R_Y=r_Y)$.}
\label{tab:crisscross}
\end{small}
\end{table}

\subsection{Data fusion with missing data} \label{app:fusionmissing}

Consider the graph of Figure~\ref{fig:fusionmissing} and the input distributions $\sI = \{p(X,Y^*,R_Y), p(Y^*,R_Y \cond \doo(X))\}$ of Section~\ref{sec:appfusionmissing}. Let $U_1$ and $U_2$ be binary latent variables with $p(U_1=1)=p(U_2=1)=1/2$ that represent the edges $X \da Y$ and $X \da R_Y$, respectively, and let $U_Y$ and $U_R$ be latent variables with the uniform distribution on $(0,1)$. The four latent variables are mutually independent, and the structural equations are
\[
X=\max(U_1,U_2), \qquad Y=\mathrm{I}\bigl(U_Y<\beta(X,U_1)\bigr), \qquad R_Y=\mathrm{I}\bigl(U_R<\rho(X,Y,U_2)\bigr),
\]
where the parameters $\beta$ and $\rho$ of models $\sM_1$ and $\sM_2$ are given in Table~\ref{tab:trialparameters}. Table~\ref{tab:trialprobabilities} presents the resulting probabilities. Both models fulfill the positivity condition, and they are faithful to the graph of Figure~\ref{fig:fusionmissing} because $X$, $Y$ and $R_Y$ are pairwise dependent, both marginally and conditionally on the third variable. 
It is seen from Table~\ref{tab:trialprobabilities} that the models agree on $\sI$ but disagree on $p(Y \cond \doo(X))$. 

\begin{table}
\begin{small}
\begin{center}
\begin{subtable}{0.4\columnwidth}
\begin{center}
\begin{tabular}{lcc}
\toprule
Parameter & $\sM_1$ & $\sM_2$ \\
\midrule
$\beta(0,0)$ & $2/5$ & $2/5$ \\
$\beta(0,1)$ & $3/5$ & $4/5$ \\
$\beta(1,0)$ & $4/5$ & $1/5$ \\
$\beta(1,1)$ & $2/5$ & $3/5$ \\
\midrule
$\rho(0,0,0)$ & $2/3$ & $2/3$ \\
$\rho(0,0,1)$ & $1/3$ & $7/12$ \\
$\rho(0,1,0)$ & $5/6$ & $5/6$ \\
$\rho(0,1,1)$ & $2/3$ & $5/12$ \\
$\rho(1,0,0)$ & $2/3$ & $1/6$ \\
$\rho(1,0,1)$ & $1/3$ & $1/2$ \\
$\rho(1,1,0)$ & $1/6$ & $2/3$ \\
$\rho(1,1,1)$ & $1/2$ & $1/3$ \\
\bottomrule
\end{tabular}
\end{center}
\caption{Parameters}
\label{tab:trialparameters}
\end{subtable}
\begin{subtable}{0.55\columnwidth}
\begin{center}
\begin{tabular}{lcc}
\toprule
Probability & $\sM_1$ & $\sM_2$ \\
\midrule
$p(X=1)$ & $3/4$ & $3/4$ \\
$p(X=0,Y^*=0)$ & $1/10$ & $1/10$ \\
$p(X=0,Y^*=1)$ & $1/12$ & $1/12$ \\
$p(X=1,Y^*=0)$ & $1/6$ & $1/6$ \\
$p(X=1,Y^*=1)$ & $1/6$ & $1/6$ \\
$p(Y^*=0 \cond \doo(X=0))$ & $1/4$ & $1/4$ \\
$p(Y^*=1 \cond \doo(X=0))$ & $3/8$ & $3/8$ \\
$p(Y^*=0 \cond \doo(X=1))$ & $1/5$ & $1/5$ \\
$p(Y^*=1 \cond \doo(X=1))$ & $1/5$ & $1/5$ \\
\midrule
$p(Y=1 \cond \doo(X=0))$ & $1/2$ & $3/5$ \\
$p(Y=1 \cond \doo(X=1))$ & $3/5$ & $2/5$ \\
\bottomrule
\end{tabular}
\end{center}
\caption{Probabilities}
\label{tab:trialprobabilities}
\end{subtable}
\end{center}
\caption{Construction for the graph of Figure~\ref{fig:fusionmissing}: $p(Y \cond \doo(X))$ is not identifiable from the observed data laws of the observational study and the trial. The latent variables $U_1$ and $U_2$ have $p(U_1=1)=p(U_2=1)=1/2$ and $X=\max(U_1,U_2)$. Variables 
$Y$ and $R_Y$ have value 1 with probabilities $\beta(X,U_1)$ and $\rho(X,Y,U_2)$ in their structural equations.
The models agree on the probabilities above the line in (b), which determine the input distributions, and disagree on those below the line.}
\label{tab:trial}
\end{small}
\end{table}

\FloatBarrier
\section{Proofs and additional remarks} \label{app:proofs}

This appendix contains the proofs of the results of Sections~\ref{sec:extending} and \ref{sec:applications}, together with the lemmas and definitions that are used only in the proofs. The results are restated.

\subsection{Extensions without faithfulness requirement} \label{app:proofsnonfaithful}

\restateresult{Theorem}{thm:nonfaithful}{\stmtnonfaithful}
\begin{proof}
By Corollary~\ref{cor:twomodels}, there exist two models, $\sM_1$ and $\sM_2$, that induce $\sG$, fulfill the positivity condition, agree on $\sI$ and disagree on $Q$. For each operation, we construct models $\sM^+_1$ and $\sM^+_2$ that induce $\sG^+$, fulfill the positivity condition, agree on $\sI^+$ and disagree on $Q$. The proof considers each of the five operations separately, and the claim for a sequence of operations follows from the application of an operation to $\sG^+$ and $\sI^+$ obtained as the result of the previous operations.
\begin{enumerate}
\item If the added edge is $X \ra Y$, the structural function of $Y$ is given $X$ as an additional argument that has a null effect, i.e., $f^+_Y(\pa(Y),x)=f_Y(\pa(Y))$ for all $x \in \val(X)$. If the added edge is $X \da Y$, a new latent variable $U'$ is given as an additional argument to the structural functions of $X$ and $Y$, and the new argument has a null effect in both functions. The extended models induce $\sG^+$ and the distributions of the variables are the same as in $\sM_1$ and $\sM_2$. Consequently, the extended models fulfill the positivity condition, agree on $\sI^+=\sI$ and disagree on $Q$.
\item Variable $Z$ is set to have the same nondegenerate Bernoulli distribution in the extended models, which ensures positivity. Because no new edges are added, $Z$ is independent of all other variables. It follows that $p^+_k(\+A_i \cup Z \cond \doo(\+B_i),\+C_i) = p_k(\+A_i \cond \doo(\+B_i),\+C_i)\,p(Z)$ for $k=1,2$, and the extended models agree on $\sI^+$ and disagree on $Q$.
\item The distributions of the variables are not changed and only the deterministic proxy $Z^*$ is added. Adding $Z^*$ does not affect the positivity condition because according to Definition~\ref{def:positivity}, positivity is not required for proxy variables. No new information is acquired in the extension because $Z^*$ is defined by a deterministic function of $Z$ and $R_Z$: each modified input distribution is either a marginal distribution of the original input distribution or a function of an original input distribution that contains both $Z$ and $R_Z$. It follows that $Q$ is not identifiable from $\sI^+$ in graph $\sG^+$.
\item
Variables are specified in the same way in both models $\sM^+_1$ and $\sM^+_2$. Let $Z$ be the variable added in edge replacement, let $U$  be the latent variable represented by edge $Z \da Y$, and let $K=|\val(X)|$. We define $U$ as a random permutation of $\val(X)$ that has the uniform distribution over all $K!$ permutations. Variable $Z$ is defined by $Z=U(X)$, i.e., the value of $X$ is relabeled according to the permutation $U$. If $X \in \+R$, then $Z \in \+R$ is binary as required. Let $\+L = \pa(Y) \setminus X$. The structural equation of $Y$ in model $\sM^+_k$ is $f^+_Y(Z=z,\+L)=f_Y(X=U^{-1}(z),\+L)$, 
where function $f_Y$ is taken from $\sM_k$ and $U^{-1}$ is the inverse permutation. Because $U^{-1}(Z)=U^{-1}(U(X))=X$, the value of $Y$ is determined exactly as in $\sM_k$. The extended models induce $\sG^+$ because $X$ is not an argument of the structural function of $Y$.

As the functions for the variables other than $Z$ and $Y$ are not changed, the distribution of $\+V$ is the same as in $\sM_k$. For every value of $X$, $U(X)$ is uniformly distributed in $\val(X)$. Thus, $Z$ is uniformly distributed in $\val(X)$ and independent of the variables of $\sM_k$, also in submodels where some of these variables are intervened on. It follows that the positivity condition is fulfilled. Variable $Z$ is added to an input distribution only if $X$ or $X^*$ is a member of $\+A_i$. Because of positivity, every value of $X$ has a positive probability in such an input distribution, and the models that agree on $\sI$ have the same set $\val(X)$. Consequently, $p^+_k(\+A_i \cup Z \cond \doo(\+B_i),\+C_i) = p_k(\+A_i \cond \doo(\+B_i),\+C_i)/K$ for $k=1,2$, and models $\sM^+_1$ and $\sM^+_2$ agree on $\sI^+$. As query $Q$ does not include $Z$ and the distribution of $\+V$ remains unchanged in edge replacement, models $\sM^+_1$ and $\sM^+_2$ disagree on $Q$.
\item The nonidentifiability follows directly from identification invariance.
\end{enumerate}
\end{proof}

\subsection{Extensions with faithfulness for the data variables} \label{app:proofsdata}

The following lemma shows that m-separation between subsets of $\+O \cup \+X$ is the same in $\sG$ and in $\sG[\+O \cup \+X]$.
\begin{lemma} \label{lem:datavariables}
Let $\sG$ be the ADMG of a missing data model and let $\+A$, $\+B$ and $\+C$ be disjoint subsets of $\+O \cup \+X$. Then $\+A$ and $\+B$ are m-separated by $\+C$ in $\sG$ if and only if $\+A$ and $\+B$ are m-separated by $\+C$ in $\sG[\+O \cup \+X]$.
\end{lemma}
\begin{proof}
Members of $\+R$ and $\+X^*$ have no children in $\+O \cup \+X$. Therefore, a directed path that ends in $\+C$ does not visit members of $\+R \cup \+X^*$, and a vertex of $\sG[\+O \cup \+X]$ is an ancestor of $\+C$ in $\sG[\+O \cup \+X]$ if and only if it is an ancestor of $\+C$ in $\sG$. Consequently, a path of $\sG[\+O \cup \+X]$ is m-connecting given $\+C$ in $\sG[\+O \cup \+X]$ if and only if it is m-connecting given $\+C$ in $\sG$. It remains to show that every path of $\sG$ between a member of $\+A$ and a member of $\+B$ that visits a vertex outside $\+O \cup \+X$ is blocked by $\+C$. A proxy has no children, and therefore it is a collider on any path that visits it. Consider then a path that visits members of $\+R$ but no proxies, and let $R_1,\ldots,R_k$ be a maximal sequence of consecutive members of $\+R$ on the path. The vertices preceding $R_1$ and following $R_k$ on the path belong to $\+O \cup \+X$. Because members of $\+R$ have no children in $\+O \cup \+X$, the edges between these vertices and $R_1$ and $R_k$ have arrowheads at $R_1$ and $R_k$. If the edge arriving at $R_i$ has an arrowhead at $R_i$ and $R_i$ is a noncollider, then $i<k$ and the edge leaving $R_i$ is $R_i \ra R_{i+1}$, which has an arrowhead at $R_{i+1}$. Starting from $R_1$, it follows that some $R_j$, $j \leq k$, is a collider. In both cases, the path has a collider in $\+R \cup \+X^*$. This collider is not an ancestor of $\+C$, and the path is blocked by $\+C$.
\end{proof}

The faithful constructions use the following binary model.
\begin{definition}[Binary replica] \label{def:binaryreplica}
Let $\sH=(\+W,\+E_{\ra},\+E_{\da})$ be an ADMG without proxy variables. A binary replica of $\sH$ is an SCM $\sM^B=\sM^B[\sH]=(\+W, \+U, \+F, p^B)$ defined as follows. All variables in $\+W$ are binary. The set $\+U$ is partitioned as $\+U = \bar{\+U} \cup \widetilde{\+U}$, where $\bar{\+U}$ contains exactly one member for each member of $\+W$ and $\widetilde{\+U}$ contains exactly one member for each bidirected edge in $\+E_{\da}$. Let $\bar{\+U}[V_i]$ denote the member of $\bar{\+U}$ linked to $V_i \in \+W$, and let $\widetilde{\+U}[V_i]$ denote the members of $\widetilde{\+U}$ corresponding to the bidirected edges connected to $V_i$. The variables in $\+U$ are mutually independent. Each variable in $\bar{\+U}$ has the continuous uniform distribution on the interval $(0,1)$, and each variable in $\widetilde{\+U}$ is binary. For $V_i \in \+W$, let $\+J_i = \pa_{\sH}(V_i) \cup \widetilde{\+U}[V_i]$ be the set that contains the parents of $V_i$ in $\sH$ and the latent variables of the bidirected edges connected to $V_i$, and let $K_i = |\+J_i|$. Let $K=\sum_i 2^{K_i} + |\widetilde{\+U}|$. Select $K$ distinct prime numbers. Assign one prime $\ell_U$ to each $U \in \widetilde{\+U}$ and one prime $\ell_i[\+j]$ to each $V_i \in \+W$ and each $\+j \in \val(\+J_i)$. The parameters of the binary replica are
\begin{align*}
p^B(U=1) &= \frac{1}{1+e^{\sqrt{\ell_U}}}, && U \in \widetilde{\+U}, \\
p^B(V_i = 1 \cond \+J_i=\+j) &= \frac{1}{1+e^{\sqrt{\ell_i[\+j]}}}, && V_i \in \+W, \ \+j \in \val(\+J_i).
\end{align*}
The value of variable $V_i$ is 1 if $\bar{\+U}[V_i]$ is smaller than $p^B(V_i = 1 \cond \+J_i=\+j)$ and 0 otherwise.
\end{definition}

The square roots of the primes guarantee that no cancellations can occur when probabilities are marginalized or conditioned.
\begin{lemma} \label{lem:binaryreplica}
A binary replica $\sM^B$ of an ADMG $\sH$ fulfills the positivity condition and is faithful to $\sH$. More precisely, let $\+A$, $\+B$ and $\+C$ be disjoint subsets of $\+W$ such that $\+A$ and $\+B$ are m-connected given $\+C$ in $\sH$, and let
\begin{equation} \label{eq:delta}
\Delta(\+a,\+b,\+c) = p^B(\+a,\+b,\+c)\,p^B(\+c) - p^B(\+a,\+c)\,p^B(\+b,\+c).
\end{equation}
Then for all values $\+a$, $\+b$ and $\+c$, $\Delta(\+a,\+b,\+c)$, regarded as a polynomial in the parameters of $\sM^B$, is not the zero polynomial, and $\Delta(\+a,\+b,\+c) \neq 0$.
\end{lemma}
\begin{proof}
The positivity condition is fulfilled because all parameters are in the open interval $(0,1)$. The binary replica is an SCM that induces $\sH$: the observed parents of $V_i$ are $\pa_{\sH}(V_i)$, and each member of $\widetilde{\+U}$ is a parent of exactly the two endpoints of the corresponding bidirected edge. Consequently, m-separation in $\sH$ implies conditional independence in $p^B$ \citep{richardson2003markov}.

Next we show that m-connectivity in $\sH$ implies conditional dependence. The probabilities in equation~\eqref{eq:delta} are sums of products of the parameters and the complements of the parameters. Thus, $\Delta(\+a,\+b,\+c)$ is a polynomial in the parameters with integer coefficients. Here and in the proofs below, the parameters are treated as indeterminates when probabilities are regarded as polynomials. A polynomial can be evaluated at any values of the parameters, including values that differ from the values given in Definition~\ref{def:binaryreplica}. Such evaluations are used only to show that a polynomial is not the zero polynomial. They do not change the binary replica, whose parameters are always the values given in Definition~\ref{def:binaryreplica}. The binary replica can be regarded as a discrete Bayesian network on the DAG whose vertices are $\+W \cup \widetilde{\+U}$ and where the parents of $V_i$ are $\+J_i$. The latent projection of this DAG onto $\+W$ is $\sH$, and therefore $\+A$ and $\+B$ are d-connected given $\+C$ in the DAG \citep{richardson2003markov}. By \citet{meek1995strong}, there exist values of the parameters, not necessarily of the form given in Definition~\ref{def:binaryreplica}, for which $\+A$ and $\+B$ are dependent given $\+C$, which means that $\Delta(\+a',\+b',\+c')$ is not the zero polynomial for some values $\+a'$, $\+b'$ and $\+c'$. Interchanging the labels 0 and 1 of a variable $V_i$ corresponds to replacing the parameters $p^B(V_i=1 \cond \+J_i=\+j)$ by $1-p^B(V_i=1 \cond \+J_i=\+j)$ and permuting the parameters of the children of $V_i$. This change of parameters is invertible and it transforms the polynomial $\Delta(\+a',\+b',\+c')$ into the polynomial $\Delta(\+a,\+b,\+c)$ where the value of $V_i$ is interchanged. All values $\+a$, $\+b$ and $\+c$ can be reached by interchanging labels, and therefore none of the polynomials $\Delta(\+a,\+b,\+c)$ is the zero polynomial.

The square roots of distinct primes are linearly independent over the rational numbers \citep{mordell1953linear}. By the Lindemann--Weierstrass theorem \citep{baker1975transcendental}, the numbers $e^{\sqrt{\ell}}$ for distinct primes $\ell$ are then algebraically independent over the rational numbers, and so are the parameters $1/(1+e^{\sqrt{\ell}})$. A polynomial with rational coefficients that is not the zero polynomial does not vanish at algebraically independent numbers. Therefore, $\Delta(\+a,\+b,\+c) \neq 0$ at the parameters of the binary replica for all values $\+a$, $\+b$ and $\+c$. Together with m-separation implying conditional independence, this proves that $\sM^B$ is faithful to $\sH$.
\end{proof}

Next we present a tool that uses a binary replica and creates a new model from an existing one by duplicating the set of possible values for the data variables. For a duplicated value $x_{x^B}$, the value $x$ is called the original coordinate and $x^B \in \{0,1\}$ the binary coordinate.
\begin{definition}[Duplicated model] \label{def:duplicated}
Let $\sM=(\+V, \+U, \+F, p)$ be a missing data model where $\+V = \+O \cup \+X \cup \+R \cup \+X^*$, let $\sG$ be the ADMG induced by $\sM$, and let $\sM^B=\sM^B[\sG[\+O \cup \+X]]=(\+O \cup \+X,\+U^B,\+F^B,p^B)$ be a binary replica of $\sG[\+O \cup \+X]$. Denote by $V^B$ the variable of $\sM^B$ that corresponds to $V \in \+O \cup \+X$. The \emph{duplicated model} $\sM^D = \sM \odot \sM^B$ is defined as follows:
\begin{enumerate}
\item The latent variables of $\sM^D$ are the latent variables $\+U$ of $\sM$ and the latent variables $\+U^B$ of $\sM^B$, and they are mutually independent.
\item The sets of possible values: For each variable $X \in \+O \cup \+X$ and each $x \in \val_{\sM}(X)$, we define $x_0$ and $x_1$ to be the duplicates of value $x$, which differ from the duplicates of the other values in $\val_{\sM}(X)$. We define $ \val_{\sM^D}(X)= \{ x_0 : x \in \val_{\sM}(X)\} \cup \{ x_1 : x \in \val_{\sM}(X)\}$ and denote $\omega(x_0)=\omega(x_1)=x$. Operator $\omega()$ is applied elementwise to vectors, and it does not change the values of the members of $\+R$ or the value \NA. For variables $R \in \+R$, we have $\val_{\sM^D}(R)=\val_{\sM}(R)$.
\item For $X \in \+O \cup \+X$, let $X^{\sM}$ denote the value given by the structural function of $X$ in $\sM$ when the values of the parents are replaced by their original coordinates, and let $X^B$ denote the value given by the structural function of $X^B$ in $\sM^B$ when the values of the parents are replaced by their binary coordinates. Then in $\sM^D$
\[
X=x_{x^B}, \quad \textrm{where } x = X^{\sM} \textrm{ and } x^B = X^B.
\]
In other words, the original coordinate of $X$ follows $\sM$ and the binary coordinate of $X$ follows $\sM^B$.
\item For $R \in \+R$, let $R^{\sM}$ denote the value given by the structural function of $R$ in $\sM$ when the values of the parents in $\+O \cup \+X$ are replaced by their original coordinates. Then in $\sM^D$
\[
R = R^{\sM}.
\]
In other words, the members of $\+R$ follow $\sM$ and do not depend on the binary coordinates.
\item Variables $X^* \in \+X^*$ are defined by Definition~\ref{def:missingdatamodel}, i.e., $X^*=X$ if $R_X=1$ and $X^*=\NA$ if $R_X=0$.
\end{enumerate}
\end{definition}

The parents of the members of $\+O \cup \+X$ belong to $\+O \cup \+X$ both in $\sM$ and in $\sM^B$, and the members of $\+R$ are defined as in $\sM$. Thus, Definition~\ref{def:duplicated} specifies a recursive SCM. In the rest of this appendix, the probabilities of an SCM refer to the probabilities $p(\+V=\+v \cond \doo(\+B=\+b))$ for all $\+B \subseteq \+V$ and all values $\+v$ and $\+b$. A binary replica $\sM^B$ is \emph{cancellation-free} for a model $\sM$, or for models $\sM_1$ and $\sM_2$, if its primes are chosen such that the numbers $e^{\sqrt{\ell}}$ are algebraically independent over the field generated by the probabilities of the models. The parameters of $\sM^B$ are then algebraically independent over this field as well. Because a polynomial that is not the zero polynomial does not vanish at values that are algebraically independent over the field generated by its coefficients, a polynomial in the parameters of $\sM^B$ with coefficients in this field vanishes at the parameters of $\sM^B$ only if it is the zero polynomial, i.e., no cancellations occur. The following lemma shows that a duplicated model is faithful with respect to the data variables even if the original model is not.
\begin{lemma} \label{lem:duplicated}
Let $\sM$, $\sG$ and $\sM^B$ be as in Definition~\ref{def:duplicated} and assume that $\sM$ fulfills the positivity condition. Let $\sM^B$ be cancellation-free for $\sM$. Then the duplicated model $\sM^D=\sM \odot \sM^B$ fulfills the positivity condition, induces $\sG$, and is faithful to $\sG$ with respect to $\+O \cup \+X$.
\end{lemma}
\begin{proof}
We use $p^D$ to denote the distribution of $\sM^D$.

The positivity condition: Let $\+w$ be a value of $\+V \setminus \+X^*$ in $\sM^D$. Consider the event where the variables of $\sM$ have the values $\omega(\+w)$ and the variables of $\sM^B$ have the binary coordinates given by $\+w$. This event implies $\+V \setminus \+X^* = \+w$ in $\sM^D$. Due to the independence of the latent variables, the probability of the event is the product of a probability of $\sM$ and a probability of $\sM^B$, and both are positive by the positivity of $\sM$ and Lemma~\ref{lem:binaryreplica}. Thus, $p^D(\+w)>0$.

Next we show that $\sM^D$ induces $\sG$. In $\sM^D$, each variable is a function of its parents in $\sG$ and latent variables because the parents of $X^B$ in $\sG[\+O \cup \+X]$ are parents of $X$ in $\sG$. The latent variables of $\sM$ are shared by the same variables as in $\sM$, and each member of $\widetilde{\+U}$ in $\sM^B$ is shared by the two endpoints of the corresponding bidirected edge of $\sG[\+O \cup \+X]$. Thus, the edges of the ADMG induced by $\sM^D$ are the edges of $\sG$ together with the edges of $\sG[\+O \cup \+X]$, i.e., $\sM^D$ induces $\sG$. Consequently, m-separation in $\sG$ implies conditional independence in $p^D$ \citep{richardson2003markov}.

Next we show that m-connectivity in $\sG$ implies conditional dependence in $p^D$ for subsets of $\+O \cup \+X$. Let $\+A$, $\+B$ and $\+C$ be disjoint subsets of $\+O \cup \+X$ such that $\+A$ and $\+B$ are m-connected given $\+C$ in $\sG$. By Lemma~\ref{lem:datavariables}, $\+A$ and $\+B$ are m-connected given $\+C$ in $\sG[\+O \cup \+X]$. Consider values $\+a$, $\+b$ and $\+c$ of $\+A$, $\+B$ and $\+C$ in $\sM^D$. The event $\{\+A=\+a,\+B=\+b,\+C=\+c\}$ in $\sM^D$ is the intersection of the event $\{\+A=\omega(\+a),\+B=\omega(\+b),\+C=\omega(\+c)\}$ of $\sM$ and the event $\{\+A^B=\+a^B,\+B^B=\+b^B,\+C^B=\+c^B\}$ of $\sM^B$, where $\+a^B$, $\+b^B$ and $\+c^B$ contain the binary coordinates. The same holds for the events $\{\+A=\+a,\+C=\+c\}$, $\{\+B=\+b,\+C=\+c\}$ and $\{\+C=\+c\}$. Due to the independence of the two layers,
\[
p^D(\+a,\+b,\+c)\,p^D(\+c) - p^D(\+a,\+c)\,p^D(\+b,\+c) = \alpha_1 \beta_1 - \alpha_2 \beta_2,
\]
where
\begin{align*}
\alpha_1 &= p(\omega(\+a),\omega(\+b),\omega(\+c))\,p(\omega(\+c)), & \alpha_2 &= p(\omega(\+a),\omega(\+c))\,p(\omega(\+b),\omega(\+c)), \\
\beta_1 &= p^B(\+a^B,\+b^B,\+c^B)\,p^B(\+c^B), & \beta_2 &= p^B(\+a^B,\+c^B)\,p^B(\+b^B,\+c^B).
\end{align*}
Here $\alpha_1$ and $\alpha_2$ are positive probabilities of $\sM$, and $\beta_1$ and $\beta_2$ are polynomials in the parameters of $\sM^B$. We first show that $\alpha_1 \beta_1 - \alpha_2 \beta_2$ is not the zero polynomial by considering two cases.
\begin{enumerate}
\item (Case $\alpha_1 \neq \alpha_2$) We evaluate the polynomial $\alpha_1 \beta_1 - \alpha_2 \beta_2$ at the values where all parameters of $\sM^B$ are equal to $1/2$. These values do not define a binary replica, but as explained in the proof of Lemma~\ref{lem:binaryreplica}, a polynomial can be evaluated at any values of the parameters. At these values, the variables of $\sM^B$ are independent and have value 1 with probability $1/2$, and $\beta_1 = \beta_2 = 2^{-|\+A|-|\+B|-2|\+C|}$. Thus, the value of the polynomial is $(\alpha_1-\alpha_2)\,2^{-|\+A|-|\+B|-2|\+C|} \neq 0$, and the polynomial is not the zero polynomial.
\item (Case $\alpha_1 = \alpha_2$) Now $\alpha_1 \beta_1 - \alpha_2 \beta_2 = \alpha_1 (\beta_1 - \beta_2) = \alpha_1 \Delta(\+a^B,\+b^B,\+c^B)$, where $\Delta$ is defined by equation~\eqref{eq:delta} for the binary replica of $\sG[\+O \cup \+X]$. As $\+A$ and $\+B$ are m-connected given $\+C$ in $\sG[\+O \cup \+X]$, Lemma~\ref{lem:binaryreplica} implies that $\Delta(\+a^B,\+b^B,\+c^B)$ is not the zero polynomial. Because $\alpha_1>0$, the polynomial $\alpha_1 \beta_1 - \alpha_2 \beta_2$ is not the zero polynomial either.
\end{enumerate}
The coefficients of $\alpha_1 \beta_1 - \alpha_2 \beta_2$ belong to the field generated by the probabilities of $\sM$. Because $\sM^B$ is cancellation-free for $\sM$, $\alpha_1 \beta_1 - \alpha_2 \beta_2 \neq 0$ at the parameters of $\sM^B$, and $\+A$ and $\+B$ are dependent given $\+C$ in $p^D$.

Together with m-separation implying conditional independence, this proves that $\sM^D$ is faithful to $\sG$ with respect to $\+O \cup \+X$.
\end{proof}

A cancellation-free binary replica always exists. The field generated by the probabilities of $\sM$ is generated by finitely many numbers and therefore has a finite transcendence degree $t$. By the Lindemann--Weierstrass theorem, the numbers $e^{\sqrt{\ell}}$ for distinct primes are algebraically independent over the rational numbers, and among any $t+n$ of them, there are $n$ numbers that are algebraically independent over the field generated by the probabilities of $\sM$. In practice, the probabilities of $\sM$ are often rational numbers or belong to the field generated by the rational numbers and the numbers $e^{\sqrt{\ell}}$ used in earlier binary replicas. In this case, it suffices to choose primes that have not been used earlier.

\restateresult{Theorem}{thm:datafaithful}{\stmtdatafaithful}
\begin{proof}
Faithful nonidentifiability with respect to $\+O \cup \+X$ implies nonidentifiability because the two models that prove the former also prove the latter by Corollary~\ref{cor:twomodels}. It remains to show that nonidentifiability implies faithful nonidentifiability with respect to $\+O \cup \+X$. Assume that $Q$ is nonidentifiable.
By Corollary~\ref{cor:twomodels}, there exist models $\sM_1$ and $\sM_2$ that induce $\sG$, fulfill the positivity condition, and agree on $\sI$ but disagree on $Q$. Let $\sM^B$ be a binary replica of $\sG[\+O \cup \+X]$ that is cancellation-free for $\sM_1$ and $\sM_2$. We define $\sM^+_1=\sM_1 \odot \sM^B$ and $\sM^+_2=\sM_2 \odot \sM^B$. By Lemma~\ref{lem:duplicated}, models $\sM^+_1$ and $\sM^+_2$ fulfill the positivity condition, induce $\sG$, and are faithful to $\sG$ with respect to $\+O \cup \+X$. Because of positivity, models that agree on an input distribution have the same sets of possible values for the variables of the input distribution, and therefore $\sM^+_1$ and $\sM^+_2$ have the same sets of possible values for these variables.

Next we show that the models agree on $\sI$. Consider an input distribution $p(\+A \cond \doo(\+B),\+C) \in \sI$ and values $\+a$, $\+b$ and $\+c$ in $\sM^+_k$, $k=1,2$. In the submodel $\doo(\+B=\+b)$ of $\sM^+_k$, the original coordinates and the members of $\+R$ are generated by the submodel $\doo(\+B=\omega(\+b))$ of $\sM_k$ and the binary coordinates by the submodel $\doo(\+B^B=\+b^B)$ of $\sM^B$, where $\+b^B$ contains the binary coordinates of the members of $\+B \cap (\+O \cup \+X)$. We express the event $\{\+A=\+a,\+C=\+c\}$ using the variables of the two layers. For $X \in \+O \cup \+X$, $X=x_{x^B}$ is equivalent to $X^{\sM}=x$ and $X^B = x^B$. A member of $\+R$ has the same value as in the original layer. A proxy $X^*$ with a value other than \NA{} is equivalent to $R_X=1$ and $X=X^*$, and $X^*=\NA$ is equivalent to $R_X=0$. Thus, the event $\{\+A=\+a,\+C=\+c\}$ is the intersection of the event $\{\+A=\omega(\+a),\+C=\omega(\+c)\}$ of $\sM_k$ and the event of $\sM^B$ that restricts the binary coordinates of the members of $(\+A \cup \+C) \cap (\+O \cup \+X)$ and of the variables whose proxies have a value other than \NA{} in $\+a$. Denoting these binary coordinates by $\+a^B$ and $\+c^B$, the independence of the two layers gives
\[
p^+_k(\+a,\+c \cond \doo(\+b)) = p_k(\omega(\+a), \omega(\+c) \cond \doo(\omega(\+b)))\, p^B(\+a^B, \+c^B \cond \doo(\+b^B)),
\]
and in the same way $p^+_k(\+c \cond \doo(\+b)) = p_k(\omega(\+c) \cond \doo(\omega(\+b)))\,p^B(\+c^B \cond \doo(\+b^B))$. Dividing the first equation by the second gives
\begin{equation} \label{eq:factorization}
p^+_k(\+a \cond \doo(\+b),\+c) = p_k(\omega(\+a) \cond \doo(\omega(\+b)),\omega(\+c))\, p^B(\+a^B \cond \doo(\+b^B),\+c^B).
\end{equation}
The same binary replica is used in both models. Therefore, $p_1(\+A \cond \doo(\+B),\+C) = p_2(\+A \cond \doo(\+B),\+C)$ implies $p^+_1(\+A \cond \doo(\+B),\+C) = p^+_2(\+A \cond \doo(\+B),\+C)$, and the models agree on $\sI$.

Finally, we show that the models disagree on $Q$. Let $\+a$, $\+b$ and $\+c$ be values for which $p_1(\+a \cond \doo(\+b),\+c) \neq p_2(\+a \cond \doo(\+b),\+c)$, and consider the corresponding values in $\sM_k^+$ where the binary coordinates are 0. Equation~\eqref{eq:factorization} also holds for $Q$, and the values of $Q$ in $\sM^+_1$ and $\sM^+_2$ are obtained by multiplying $p_1(\+a \cond \doo(\+b),\+c)$ and $p_2(\+a \cond \doo(\+b),\+c)$ by the same positive probability of $\sM^B$. Thus, the models disagree on $Q$.
\end{proof}

\restateresult{Corollary}{cor:datafaithful}{\stmtcordatafaithful}
\begin{proof}
By Theorem~\ref{thm:nonfaithful}, $Q$ is nonidentifiable from $\sI^+$ in $\sG^+$, and by Theorem~\ref{thm:datafaithful}, $Q$ is faithfully nonidentifiable with respect to $\+O \cup \+X$ from $\sI^+$ in $\sG^+$.
\end{proof}

\begin{remark} \label{rem:datafaithful}
Faithfulness with respect to $\+O \cup \+X$ does not concern conditional independences that involve members of $\+R$. In the duplicated models used in the proof of Theorem~\ref{thm:datafaithful}, the members of $\+R$ depend only on the original coordinates, and the dependencies created by an extension do not reach them. For instance, if edge $X \ra Y$ is added to a graph that has edge $Y \ra R_Y$, then $X$ and $R_Y$ may be m-connected given some set in $\sG^+$ but conditionally independent given this set in the duplicated models. Faithfulness for the members of $\+R$ is considered in Section~\ref{sec:faithfulall}.
\end{remark}

\subsection{Extensions with faithfulness for all variables} \label{app:proofsall}

To make the dependencies created by an extension reach the members of $\+R$, we let the binary model affect a set of members of $\+R$, which we denote by $\+R_0$: a member of $\+R_0$ has value 1 only if it has value 1 both in the original model and in the binary model. This is possible when the members of $\+R_0$ have no children in $\+R$ and are not conditioning variables in the input distributions. The members of $\+R \setminus \+R_0$ are defined as the members of $\+R$ in Definition~\ref{def:duplicated}.
\begin{definition}[Duplicated model with modified $\+R_0$] \label{def:duplicated0}
Let $\sM$ and $\sG$ be as in Definition~\ref{def:duplicated}, let $\+R_0 \subseteq \+R$ be a set of members of $\+R$ that have no children in $\+R$ in $\sG$, and let $\sM^B$ be a binary replica of $\sG[\+O \cup \+X \cup \+R_0]$. Denote by $V^B$ the variable of $\sM^B$ that corresponds to $V \in \+O \cup \+X \cup \+R_0$. The duplicated model $\sM^D = \sM \odot_{\+R_0} \sM^B$ is defined as in Definition~\ref{def:duplicated} with the following exception. For $R \in \+R_0$,
let $R^B$ denote the value given by the structural function of $R^B$ in $\sM^B$ when the values of the parents are replaced by their binary coordinates. Then in $\sM^D$
\[
R = R^{\sM} R^B,
\]
i.e., $R=1$ if and only if both $R^{\sM}=1$ and $R^B=1$. In the missing data interpretation, a value is observed in the duplicated model only if it is observed both in the original model and in the binary replica.
\end{definition}
A member of $\+R_0$ cannot have a parent in $\+R_0$ because such a parent would have a child in $\+R$. Thus, the parents of the members of $\+R_0$ in $\sG[\+O \cup \+X \cup \+R_0]$ belong to $\+O \cup \+X$, and $R^B$ depends only on binary coordinates. The members of $\+R_0$ are not parents of any variable other than proxies, and Definition~\ref{def:duplicated0} specifies a recursive SCM. For $\+R_0=\emptyset$, Definition~\ref{def:duplicated0} reduces to Definition~\ref{def:duplicated}.

The dependencies in the duplicated model come from two sources: the original model and the binary replica.
\begin{lemma} \label{lem:duplicated0}
Let $\sM$, $\sG$, $\+R_0$ and $\sM^B$ be as in Definition~\ref{def:duplicated0}, let $\+W = \+O \cup \+X \cup \+R_0$, and assume that $\sM$ fulfills the positivity condition. Let $\sM^B$ be cancellation-free for $\sM$. Then the duplicated model $\sM^D=\sM \odot_{\+R_0} \sM^B$ fulfills the positivity condition and induces $\sG$. Furthermore, let $\+A$, $\+B$ and $\+C$ be disjoint subsets of $\+V \setminus \+X^*$. Then $\+A$ and $\+B$ are dependent given $\+C$ in $\sM^D$ if
\begin{enumerate}[label=(\alph*)]
\item $\+A$ and $\+B$ are dependent given $\+C$ in $\sM$, or
\item $\+A \cap \+W$ and $\+B \cap \+W$ are m-connected given $\+C \cap \+W$ in $\sG[\+W]$.
\end{enumerate}
\end{lemma}
\begin{proof}
We use $p^D$ to denote the distribution of $\sM^D$. The positivity condition and the induced ADMG are obtained as in the proof of Lemma~\ref{lem:duplicated}. In the event considered for positivity, $R^{\sM}$ has the value of $R$ in $\+w$ and $R^B=1$ for $R \in \+R_0$. The edges of the ADMG induced by $\sM^D$ are the edges of $\sG$ together with the edges of $\sG[\+W]$, i.e., $\sM^D$ induces $\sG$.

Condition (a): Let $\+a'$, $\+b'$ and $\+c'$ be values of $\+A$, $\+B$ and $\+C$ in $\sM$ for which $p(\+a',\+b',\+c')\,p(\+c') - p(\+a',\+c')\,p(\+b',\+c') \neq 0$, and let $\+a$, $\+b$ and $\+c$ be the values in $\sM^D$ where the original coordinates and the values of the members of $\+R$ are given by $\+a'$, $\+b'$ and $\+c'$ and the binary coordinates are 0. The difference
\[
\Delta^D(\+a,\+b,\+c) = p^D(\+a,\+b,\+c)\,p^D(\+c) - p^D(\+a,\+c)\,p^D(\+b,\+c)
\]
is a polynomial in the parameters of $\sM^B$ whose coefficients belong to the field generated by the probabilities of $\sM$. We evaluate this polynomial at the values where the parameters $p^B(V_i=1 \cond \+J_i=\+j)$ are equal to 1 for all $V_i \in \+R_0$ and all $\+j$, and all other parameters of $\sM^B$ are equal to $1/2$. These values do not define a binary replica, but as explained in the proof of Lemma~\ref{lem:binaryreplica}, they can be used to show that a polynomial is not the zero polynomial. At these values, $R^B=1$ with probability 1, and therefore $R=R^{\sM}$ for all $R \in \+R_0$. Thus, the original coordinates and the members of $\+R$ follow $\sM$, and the binary coordinates are independent of each other and of the original coordinates and have value 0 with probability $1/2$. Let $n_1$, $n_2$, $n_3$ and $n_4$ denote the numbers of data variables in $\+A \cup \+B \cup \+C$, $\+C$, $\+A \cup \+C$ and $\+B \cup \+C$, respectively. Then the value of $\Delta^D(\+a,\+b,\+c)$ at these values of the parameters is
\[
2^{-n_1 - n_2}\left(p(\+a',\+b',\+c')\,p(\+c') - p(\+a',\+c')\,p(\+b',\+c')\right) \neq 0
\]
because $n_1 + n_2 = n_3 + n_4$. Thus, $\Delta^D(\+a,\+b,\+c)$ is not the zero polynomial. Because $\sM^B$ is cancellation-free for $\sM$, $\Delta^D(\+a,\+b,\+c) \neq 0$ at the parameters of $\sM^B$, and $\+A$ and $\+B$ are dependent given $\+C$ in $p^D$.

Condition (b): Consider values $\+a$, $\+b$ and $\+c$ of $\+A$, $\+B$ and $\+C$ in $\sM^D$ where the members of $\+R_0$ have value 1. For such values, the event $\{\+A=\+a,\+B=\+b,\+C=\+c\}$ in $\sM^D$ is the intersection of the event $\{\+A=\omega(\+a),\+B=\omega(\+b),\+C=\omega(\+c)\}$ of $\sM$, where $R^{\sM}=1$ for the members of $\+R_0$, and the event $\{(\+A \cap \+W)^B=\+a^B,(\+B \cap \+W)^B=\+b^B,(\+C \cap \+W)^B=\+c^B\}$ of $\sM^B$, where $\+a^B$, $\+b^B$ and $\+c^B$ contain the binary coordinates and value 1 for the members of $\+R_0$. In the same way, each of the events $\{\+A=\+a,\+C=\+c\}$, $\{\+B=\+b,\+C=\+c\}$ and $\{\+C=\+c\}$ in $\sM^D$ is the intersection of an event of $\sM$ and an event of $\sM^B$. These events are obtained from the events above by removing the restrictions that concern $\+B$, $\+A$, or both $\+A$ and $\+B$, respectively. For instance, $\{\+A=\+a,\+C=\+c\}$ is the intersection of the event $\{\+A=\omega(\+a),\+C=\omega(\+c)\}$ of $\sM$ and the event $\{(\+A \cap \+W)^B=\+a^B,(\+C \cap \+W)^B=\+c^B\}$ of $\sM^B$. When a member $R$ of $\+R_0$ is removed from an event, no restriction remains on $R^{\sM}$ or $R^B$, because $R$ has no children other than proxies, and therefore no other variable in the event depends on $R$. Due to the independence of the two layers, the probability of each of the four events in $\sM^D$ is the product of the probabilities of the corresponding events of $\sM$ and $\sM^B$, and
\[
\Delta^D(\+a,\+b,\+c) = \alpha_1 \beta_1 - \alpha_2 \beta_2,
\]
where
\begin{align*}
\alpha_1 &= p(\omega(\+a),\omega(\+b),\omega(\+c))\,p(\omega(\+c)), & \alpha_2 &= p(\omega(\+a),\omega(\+c))\,p(\omega(\+b),\omega(\+c)), \\
\beta_1 &= p^B(\+a^B,\+b^B,\+c^B)\,p^B(\+c^B), & \beta_2 &= p^B(\+a^B,\+c^B)\,p^B(\+b^B,\+c^B).
\end{align*}
Here $\alpha_1$ and $\alpha_2$ are positive probabilities of $\sM$, and $\beta_1$ and $\beta_2$ are probabilities of the binary replica of $\sG[\+W]$ for the sets $\+A \cap \+W$, $\+B \cap \+W$ and $\+C \cap \+W$. As $\+A \cap \+W$ and $\+B \cap \+W$ are m-connected given $\+C \cap \+W$ in $\sG[\+W]$, the argument in the proof of Lemma~\ref{lem:duplicated} shows that $\Delta^D(\+a,\+b,\+c) \neq 0$, and $\+A$ and $\+B$ are dependent given $\+C$ in $p^D$.
\end{proof}

Lemma~\ref{lem:duplicated0} implies that $\sM^D$ is faithful to $\sG$ if each pair of sets $\+A$ and $\+B$ that are m-connected given $\+C$ in $\sG$ fulfills condition (a) or condition (b). The next lemma shows that duplicated models preserve the agreement and disagreement of two models.
\begin{lemma} \label{lem:agreement}
Let $\sM_1$ and $\sM_2$ be missing data models that induce $\sG$, fulfill the positivity condition, and agree on the input distributions $\sI$ but disagree on query $Q$. Let $\+R_0$ be a set of members of $\+R$ that have no children in $\+R$ in $\sG$ and are not conditioning variables in the input distributions $\sI$. Let $\sM^B$ be a binary replica of $\sG[\+O \cup \+X \cup \+R_0]$ that is cancellation-free for $\sM_1$ and $\sM_2$. Then $\sM^+_1=\sM_1 \odot_{\+R_0} \sM^B$ and $\sM^+_2=\sM_2 \odot_{\+R_0} \sM^B$ agree on $\sI$ and disagree on $Q$.
\end{lemma}
\begin{proof}
Because of positivity, models that agree on an input distribution have the same sets of possible values for the variables of the input distribution, and therefore $\sM^+_1$ and $\sM^+_2$ have the same sets of possible values for these variables.

First we show that the models agree on $\sI$. Consider an input distribution $p(\+A \cond \doo(\+B),\+C) \in \sI$ and values $\+a$, $\+b$ and $\+c$ in $\sM^+_k$, $k=1,2$. In the submodel $\doo(\+B=\+b)$ of $\sM^+_k$, the original coordinates, the members of $\+R \setminus \+R_0$ and the variables $R^{\sM}$, $R \in \+R_0$, are generated by the submodel $\doo(\+B=\omega(\+b))$ of $\sM_k$, and the binary coordinates and the variables $R^B$, $R \in \+R_0$, are generated by the submodel $\doo(\+B^B=\+b^B)$ of $\sM^B$. Here $\+B^B$ consists of the variables of $\sM^B$ that correspond to the members of $\+B \cap (\+O \cup \+X \cup \+R_0)$, and $\+b^B$ contains the binary coordinates of the members of $\+B \cap (\+O \cup \+X)$ and the value 1 for the members of $\+B \cap \+R_0$. Thus, for $R \in \+B \cap \+R_0$ with value $r$ in $\+b$, we have $R^{\sM}=r$, $R^B=1$ and $R = R^{\sM}R^B = r$, as required by the intervention. Fixing $R^B=1$ does not affect the other variables of $\sM^B$ because the members of $\+R_0$ have no children in $\sG[\+O \cup \+X \cup \+R_0]$. We express the event $\{\+A=\+a,\+C=\+c\}$ using the variables of the two layers as in the proof of Theorem~\ref{thm:datafaithful}. The members of $\+R \setminus \+R_0$ have the same values as in the original layer. In the submodel, for $R \in \+R_0$, $R=1$ is equivalent to $R^{\sM}=1$ and $R^B=1$, and the indicator function of $R=0$ is $1-\mathrm{I}(R^{\sM}=1)\mathrm{I}(R^B=1)$. Let $\+Z$ denote the set of members $R$ of $\+R_0$ for which the event $\{\+A=\+a\}$ implies $R=0$. This is the case if $R \in \+A$ and $R$ has value 0 in $\+a$, or if $R$ is the response indicator $R_X$ of a variable $X$ whose proxy $X^*$ belongs to $\+A$ and has value \NA{} in $\+a$. By the assumption of the lemma, the event $\{\+C=\+c\}$ does not restrict any member of $\+R_0$.

The event $R=0$ for $R \in \+Z$ does not split into an event of $\sM_k$ and an event of $\sM^B$ because it contains three combinations of the values of $R^{\sM}$ and $R^B$, but its complement $R=1$ does. To illustrate, let $\+Z=\{R\}$, and let $F=\{\+A'=\+a',\+C=\+c\}$, where $\+A'$ is obtained from $\+A$ by removing $R$, or the proxy of $R$ if $R \notin \+A$, and $\+a'$ is the corresponding subvector of $\+a$. Then $\{\+A=\+a,\+C=\+c\} = F \cap \{R=0\}$, and since $R=1$ is equivalent to $R^{\sM}=1$ and $R^B=1$,
\[
p^+_k(\+A=\+a,\+C=\+c \cond \doo(\+b)) = p^+_k(F \cond \doo(\+b)) - p^+_k(F, R^{\sM}=1, R^B=1 \cond \doo(\+b)),
\]
and both probabilities on the right-hand side are products of a probability of $\sM_k$ and a probability of $\sM^B$. In general, multiplying out the product $\prod_{R \in \+Z} \bigl(1-\mathrm{I}(R^{\sM}=1)\mathrm{I}(R^B=1)\bigr)$ gives the sum
\[
\sum_{\+S \subseteq \+Z} (-1)^{|\+S|} \prod_{R \in \+S} \mathrm{I}(R^{\sM}=1) \prod_{R \in \+S} \mathrm{I}(R^B=1),
\]
where $\+S$ is the set of members of $\+Z$ for which the term $-\mathrm{I}(R^{\sM}=1)\mathrm{I}(R^B=1)$ is chosen from the factor. Using this expansion and the independence of the two layers, we obtain
\begin{equation} \label{eq:inclusionexclusion}
p^+_k(\+a,\+c \cond \doo(\+b)) = \sum_{\+S \subseteq \+Z} (-1)^{|\+S|}\, p_k(E_{\+S}, \omega(\+c) \cond \doo(\omega(\+b)))\, p^B(E^B_{\+S}, \+c^B \cond \doo(\+b^B)),
\end{equation}
where $\+c^B$ contains the binary coordinates of the members of $\+C \cap (\+O \cup \+X)$, and the events $E_{\+S}$ and $E^B_{\+S}$ are defined as follows.
\begin{itemize}
\item The event $E_{\+S}$ of $\sM_k$ is obtained from the event $\{\+A=\omega(\+a)\}$ by changing the restrictions that concern the members of $\+Z$. For $R \in \+S$, the restriction $R=0$ is replaced by $R=1$, or if the restriction is given by a proxy, $X^*=\NA$ is replaced by $X^* \neq \NA$. For $R \in \+Z \setminus \+S$, the restriction concerning $R$ or its proxy is removed. The other restrictions are kept.
\item The event $E^B_{\+S}$ of $\sM^B$ restricts the binary coordinates and some members of $\+R_0$. The binary coordinates of the members of $\+A \cap (\+O \cup \+X)$ and of the variables whose proxies belong to $\+A$ and have a value other than \NA{} in $\+a$ are restricted to the values given by $\+a$. In addition, $R^B=1$ is required for $R \in \+S$ and for the members $R$ of $\+R_0$ for which the event $\{\+A=\+a\}$ implies $R=1$.
\end{itemize}
In other words, the term for $\+S$ treats the members of $\+S$ as if they had value 1 in both layers and leaves the members of $\+Z \setminus \+S$ unrestricted. If $R_X \in \+S$ and $X^*$ has value \NA{} in $\+a$, the term for $\+S$ requires that $X$ is observed in both layers but does not require any particular value of $X$: $E_{\+S}$ requires only $X^* \neq \NA$, and $E^B_{\+S}$ requires $R_X^B=1$ but does not restrict the binary coordinate of $X$.
In the same way,
\[
p^+_k(\+c \cond \doo(\+b)) = p_k(\omega(\+c) \cond \doo(\omega(\+b)))\,p^B(\+c^B \cond \doo(\+b^B)).
\]
Dividing equation~\eqref{eq:inclusionexclusion} by this probability gives
\[
p^+_k(\+a \cond \doo(\+b),\+c) = \sum_{\+S \subseteq \+Z} (-1)^{|\+S|}\, p_k(E_{\+S} \cond \doo(\omega(\+b)),\omega(\+c))\, p^B(E^B_{\+S} \cond \doo(\+b^B),\+c^B).
\]
The event $E_{\+S}$ restricts only members of $\+A$. Thus, $p_k(E_{\+S} \cond \doo(\omega(\+b)),\omega(\+c))$ is obtained from the input distribution $p_k(\+A \cond \doo(\+B),\+C)$ by summing over the values of the unrestricted members of $\+A$ and, for a restriction $X^* \neq \NA$, over the values of $X^*$ other than \NA. The probabilities of $\sM^B$ are the same in both models because the same binary replica is used. Therefore, $p_1(\+A \cond \doo(\+B),\+C) = p_2(\+A \cond \doo(\+B),\+C)$ implies $p^+_1(\+A \cond \doo(\+B),\+C) = p^+_2(\+A \cond \doo(\+B),\+C)$, and the models agree on $\sI$.

Finally, we show that the models disagree on $Q$. Let $\+a$, $\+b$ and $\+c$ be values for which $p_1(\+a \cond \doo(\+b),\+c) \neq p_2(\+a \cond \doo(\+b),\+c)$, and consider the corresponding values in $\sM_k^+$ where the binary coordinates are 0. The value of $Q$ in $\sM^+_k$ is a ratio $N_k/D_k$, where $N_k$ and $D_k$ are polynomials in the parameters of $\sM^B$ whose coefficients belong to the field generated by the probabilities of $\sM_1$ and $\sM_2$, and $D_k$ is positive at the parameters of $\sM^B$. The difference of the values of $Q$ in $\sM^+_1$ and $\sM^+_2$ is $(N_1 D_2 - N_2 D_1)/(D_1 D_2)$. We evaluate the polynomials at the values where the parameters $p^B(V_i=1 \cond \+J_i=\+j)$ are equal to 1 for all $V_i \in \+R_0$ and all $\+j$, and all other parameters of $\sM^B$ are equal to $1/2$. As explained in the proof of Lemma~\ref{lem:binaryreplica}, these values are used only to show that a polynomial is not the zero polynomial. At these values, $R=R^{\sM}$ for all $R \in \+R_0$, the binary coordinates are independent of each other and of the original coordinates, $D_1$ and $D_2$ are positive, and $N_k/D_k$ is $p_k(\+a \cond \doo(\+b),\+c)$ multiplied by a positive factor that is the same for $k=1,2$. Thus, $N_1 D_2 - N_2 D_1$ is nonzero at these values and is not the zero polynomial. Because $\sM^B$ is cancellation-free for $\sM_1$ and $\sM_2$, $N_1 D_2 - N_2 D_1 \neq 0$ at the parameters of $\sM^B$, and the models disagree on $Q$.
\end{proof}

\restateresult{Theorem}{thm:faithful}{\stmtfaithful}
\begin{proof}
By Corollary~\ref{cor:twomodels}, there exist models $\sM_1$ and $\sM_2$ that are faithful to $\sG$, fulfill the positivity condition, and agree on $\sI$ but disagree on $Q$.
The proof considers each of the four operations separately, and the claim for a sequence of operations follows from the application of an operation to $\sG^+$ and $\sI^+$ obtained as the result of the previous operations.
\begin{enumerate}
\item (Adding an edge) Let $\sM'_1$ and $\sM'_2$ be the models constructed in item~1 of the proof of Theorem~\ref{thm:nonfaithful}. They induce $\sG^+$, fulfill the positivity condition, agree on $\sI^+=\sI$ and disagree on $Q$. The distribution of the variables in $\sM'_k$ is the same as in $\sM_k$, and therefore, if $\+A$ and $\+B$ are m-connected given $\+C$ in $\sG^0=\sG$, then $\+A$ and $\+B$ are dependent given $\+C$ in $\sM'_k$. Let $\+R_0$ be the set of free members of $\+R$, which have no children in $\+R$ in $\sG^+$ and are not conditioning variables in $\sI^+$, let $\+W$ be the set of data variables and free members of $\+R$ in $\sG^+$, and let $\sM^B$ be a binary replica of $\sG^+[\+W]$ that is cancellation-free for $\sM'_1$ and $\sM'_2$. We define $\sM^+_1=\sM'_1 \odot_{\+R_0} \sM^B$ and $\sM^+_2=\sM'_2 \odot_{\+R_0} \sM^B$. By Lemma~\ref{lem:agreement}, models $\sM^+_1$ and $\sM^+_2$ agree on $\sI^+$ and disagree on $Q$. By Lemma~\ref{lem:duplicated0}, models $\sM^+_1$ and $\sM^+_2$ fulfill the positivity condition and induce $\sG^+$, and therefore m-separation in $\sG^+$ implies conditional independence. Let $\+A$, $\+B$ and $\+C$ be disjoint sets of variables other than proxies such that $\+A$ and $\+B$ are m-connected given $\+C$ in $\sG^+$. If $\+A$ and $\+B$ are m-connected given $\+C$ in $\sG^0$, they are dependent given $\+C$ in $\sM'_k$, and by condition (a) of Lemma~\ref{lem:duplicated0}, they are dependent given $\+C$ in $\sM^+_k$. Otherwise, condition (*) implies that $\+A \cap \+W$ and $\+B \cap \+W$ are m-connected given $\+C \cap \+W$ in $\sG^+[\+W]$, and by condition (b) of Lemma~\ref{lem:duplicated0}, $\+A$ and $\+B$ are dependent given $\+C$ in $\sM^+_k$. Thus, models $\sM^+_1$ and $\sM^+_2$ are faithful to $\sG^+$.

\item (Adding a vertex $Z$) Variable $Z$ is set to be independent of all other variables and to have the same nondegenerate Bernoulli distribution in both $\sM_1^+$ and $\sM_2^+$. This definition ensures positivity. Faithfulness is guaranteed
because $Z$ is disconnected in $\sG^+$ and independent of all other variables. As $Z$ does not provide any information on other variables, $p^+_k(\+A_i \cup Z \cond \doo(\+B_i),\+C_i) = p_k(\+A_i \cond \doo(\+B_i),\+C_i)\,p(Z)$, and the models agree on $\sI^+$ and disagree on $Q$.
\item (Adding a proxy $Z^*$) The distributions of the variables are not changed and only the deterministic proxy $Z^*$ is added. No new information is acquired in the extension because $Z^*$ is defined by a deterministic function of $Z$ and $R_Z$, and each modified input distribution is a marginal distribution of the original input distribution or a function of it. It follows that the models agree on $\sI^+$ and disagree on $Q$. Adding $Z^*$ does not affect the positivity condition because according to Definition~\ref{def:positivity}, positivity is not required for proxy variables. By Definition~\ref{def:faithfulness}, faithfulness considerations do not concern proxy variables, and all paths through $Z^*$ are blocked because $Z^*$ is a collider without descendants. Thus, the models are faithful to $\sG^+$.

\item (Replacing an edge $X \ra Y$ by inserting mediator $Z$) Let $\sM'_1$ and $\sM'_2$ be the models constructed in item~4 of the proof of Theorem~\ref{thm:nonfaithful}. They induce $\sG^+$, fulfill the positivity condition, agree on $\sI^+$ and disagree on $Q$. In $\sM'_k$, the mediator is $Z=U(X)$, where $U$ is a latent random permutation of $\val(X)$ with the uniform distribution, and the structural function of $Y$ is obtained from the structural function of $Y$ in $\sM_k$ by replacing the argument $X$ by $U^{-1}(Z)$, which equals $X$. Consequently, the distribution of the variables of $\sG$ in $\sM'_k$ is the same as in $\sM_k$, and $Z$ is uniformly distributed on $\val(X)$ and independent of the variables of $\sG$.

First we show that if $\+A$ and $\+B$ are m-connected given $\+C$ in $\sG^0$, then $\+A$ and $\+B$ are dependent given $\+C$ in $\sM'_k$. Here $\+A$, $\+B$ and $\+C$ are disjoint sets of vertices of $\sG^+$ other than proxies. As $Z$ is an isolated vertex in $\sG^0$, an m-connecting path between $\+A$ and $\+B$ given $\+C$ in $\sG^0$ does not visit $Z$, and its colliders are ancestors of $\+C \setminus Z$. Thus, $\+A \setminus Z$ and $\+B \setminus Z$ are nonempty and m-connected given $\+C \setminus Z$ in $\sG$. Because $\sM_k$ is faithful to $\sG$, $\+A \setminus Z$ and $\+B \setminus Z$ are dependent given $\+C \setminus Z$ in $\sM_k$ and also in $\sM'_k$, where the variables of $\sG$ have the same distribution. Because $Z$ is independent of the variables of $\sG$ in $\sM'_k$, adding $Z$ to the conditioning set does not change the conditional distribution, and $\+A \setminus Z$ and $\+B \setminus Z$ are dependent given $\+C$ in $\sM'_k$. If $\+A$ and $\+B$ were independent given $\+C$, their subsets $\+A \setminus Z$ and $\+B \setminus Z$ would also be independent given $\+C$. Therefore, $\+A$ and $\+B$ are dependent given $\+C$ in $\sM'_k$.

Next we construct the extended models. Let $\+R_0$ be the set of free members of $\+R$, which have no children in $\+R$ in $\sG^+$ and are not conditioning variables in $\sI^+$, and let $\+W$ be the set of data variables and free members of $\+R$ in $\sG^+$. The mediator $Z$ is a data variable, and therefore $Z \in \+W$. Let $\sM^B$ be a binary replica of $\sG^+[\+W]$ that is cancellation-free for $\sM'_1$ and $\sM'_2$. As explained after Lemma~\ref{lem:duplicated}, such a binary replica exists. We define $\sM^+_1=\sM'_1 \odot_{\+R_0} \sM^B$ and $\sM^+_2=\sM'_2 \odot_{\+R_0} \sM^B$. The duplicated models are well defined: in $\sM^+_k$, the structural function of $Y$ in $\sM'_k$ is applied to the original coordinates of the parents in $\+O \cup \+X$ (items~3 and~4 of Definition~\ref{def:duplicated}). In particular, $U^{-1}$ is applied to the original coordinate of $Z$, which belongs to $\val(X)$ and is mapped to the original coordinate of $X$.

The members of $\+R_0$ have no children in $\+R$ in $\sG^+$ and are not conditioning variables in $\sI^+$. Thus, by Lemma~\ref{lem:agreement}, models $\sM^+_1$ and $\sM^+_2$ agree on $\sI^+$ and disagree on $Q$. By Lemma~\ref{lem:duplicated0}, models $\sM^+_1$ and $\sM^+_2$ fulfill the positivity condition and induce $\sG^+$, and therefore m-separation in $\sG^+$ implies conditional independence. Let $\+A$, $\+B$ and $\+C$ be disjoint sets of vertices of $\sG^+$ other than proxies such that $\+A$ and $\+B$ are m-connected given $\+C$ in $\sG^+$. If $\+A$ and $\+B$ are m-connected given $\+C$ in $\sG^0$, they are dependent given $\+C$ in $\sM'_k$ as shown above, and by condition (a) of Lemma~\ref{lem:duplicated0}, they are dependent given $\+C$ in $\sM^+_k$. Otherwise, condition (*) implies that $\+A \cap \+W$ and $\+B \cap \+W$ are m-connected given $\+C \cap \+W$ in $\sG^+[\+W]$, and by condition (b) of Lemma~\ref{lem:duplicated0}, $\+A$ and $\+B$ are dependent given $\+C$ in $\sM^+_k$. Thus, models $\sM^+_1$ and $\sM^+_2$ are faithful to $\sG^+$.
\end{enumerate}
\end{proof}

\begin{remark}
The following observations describe which edges can be added in operation~\ref{op:addedge} of Definition~\ref{def:faithfuloperations}.
\begin{itemize}
\item If $\sG^+$ has no directed edges between members of $\+R$ and the input distributions $\sI^+$ are not conditioned on members of $\+R$, there are no fixed members. Then only the proxies are deleted in condition (*), and because proxies are colliders without descendants, deleting them does not change m-separation between the other vertices. Thus, every permissible edge can be added in operation~\ref{op:addedge}, and every edge that starts from a data variable can be replaced in operation~\ref{op:replaceedge}.
\item An edge between data variables or an edge into a free member of $\+R$ can be added if the dependencies created by the edge do not reach fixed members. For instance, let $\sG$ have edges $O_1 \ra X$, $O_1 \ra Y$, $O_1 \ra R_X$, $O_1 \ra R_Y$ and $R_X \ra R_Y$, where $R_X$ and $R_Y$ are the response indicators of $X$ and $Y$. Member $R_X$ is fixed because it has the child $R_Y$. Condition (*) holds for adding edge $X \ra Y$. Intuitively, $R_X$ is connected to the data variables only through $O_1$, which is already a parent of both $X$ and $Y$, and therefore the new edge does not create m-connections that involve $R_X$. On the other hand, let $\sG$ have edges $O_1 \ra X$, $O_1 \ra Y$, $O_1 \ra R_X$, $Y \ra R_Y$ and $R_Y \ra R_X$. Now $R_Y$ is fixed, and edge $X \ra Y$ cannot be added because $X$ and $R_Y$ are m-connected given $O_1$ in $\sG^+$ via the path $X \ra Y \ra R_Y$ but m-separated by $O_1$ in $\sG$. In both graphs, faithful nonidentifiability with respect to the data variables is preserved by Corollary~\ref{cor:datafaithful}.
\item An edge $R \ra R'$ between members of $\+R$ can be added if and only if adding it does not change m-separation between the vertices of $\sG$ other than proxies. To see this, note that the edge makes $R$ fixed. Thus, $R \notin \+W$, the new edge does not belong to $\sG^+[\+W]$, and $\sG^+[\+W] = \sG[\+W]$. If $\+A \cap \+W$ and $\+B \cap \+W$ are m-connected given $\+C \cap \+W$ in $\sG[\+W]$, then $\+A$ and $\+B$ are m-connected given $\+C$ in $\sG$. Consequently, condition (*) does not hold for any m-connection that is created by the edge. Conversely, if the edge creates no m-connections, condition (*) holds trivially. In particular, $R$ and $R'$ must be m-connected given every set in $\sG$ because they are adjacent in $\sG^+$.
\end{itemize}
\end{remark}

\begin{remark}
The existence of edge $R \da R'$ in $\sG$ is neither sufficient nor necessary for adding edge $R \ra R'$ in operation~\ref{op:addedge} of Definition~\ref{def:faithfuloperations}. In the following examples, $R_X$ and $R_Y$ are the response indicators of $X$ and $Y$, and edge $R_X \ra R_Y$ is added.
\begin{itemize}
\item Let $\sG$ have edges $X \ra Y$, $X \ra R_Y$ and $R_X \da R_Y$. Edge $R_X \ra R_Y$ can be added because $R_X$ has no parents and its only edge other than the edge to its proxy is $R_X \da R_Y$. Therefore, a path that starts with $R_X \ra R_Y$ is m-connecting if and only if the same path that starts with $R_X \da R_Y$ is m-connecting, and $R_X$ cannot be a collider. Adding the edge does not change m-separation.
\item Let $\sG$ have edges $X \ra Y$, $X \ra R_X$, $Y \ra R_Y$ and $R_X \da R_Y$. Edge $R_X \ra R_Y$ cannot be added although $R_X \da R_Y$ exists: $X$ and $R_Y$ are m-connected given $Y$ in $\sG^+$ via the path $X \ra R_X \ra R_Y$ but m-separated by $Y$ in $\sG$, where $R_X$ is a collider on the path $X \ra R_X \da R_Y$.
\item Let $\sG$ have edges $R_X \da X$, $X \da R_Y$, $X \ra Y$ and $Y \ra R_Y$. Now $R_X$ and $R_Y$ are not adjacent, but they are m-connected given every set: via the path $R_X \da X \ra Y \ra R_Y$ when neither $X$ nor $Y$ is in the conditioning set, and via the path $R_X \da X \da R_Y$ otherwise because $X$ is an ancestor of $Y$. It can be verified that adding edge $R_X \ra R_Y$ does not change m-separation between $X$, $Y$, $R_X$ and $R_Y$, and therefore the edge can be added.
\end{itemize}
\end{remark}

\restateresult{Corollary}{cor:faithfulization}{\stmtfaithfulization}
\begin{proof}
By Corollary~\ref{cor:twomodels}, there exist models $\sM_1$ and $\sM_2$ that induce $\sG$, fulfill the positivity condition, and agree on $\sI$ but disagree on $Q$. Let $\+R_0=\+R$ and $\+W=\+V \setminus \+X^*$, and let $\sM^B$ be a binary replica of $\sG[\+W]$ that is cancellation-free for $\sM_1$ and $\sM_2$. We define $\sM^+_1=\sM_1 \odot_{\+R} \sM^B$ and $\sM^+_2=\sM_2 \odot_{\+R} \sM^B$. By Lemma~\ref{lem:agreement}, the models agree on $\sI$ and disagree on $Q$. By Lemma~\ref{lem:duplicated0}, the models fulfill the positivity condition and induce $\sG$. If $\+A$ and $\+B$ are m-connected given $\+C$ in $\sG$, they are m-connected given $\+C$ in $\sG[\+W]$ because proxies are colliders without descendants, and by condition (b) of Lemma~\ref{lem:duplicated0}, they are dependent given $\+C$ in $\sM^+_k$. Thus, the models are faithful to $\sG$.
\end{proof}

\subsection{Missing data} \label{app:proofsmissing}

\restateresult{Corollary}{cor:selfcensoring}{\stmtselfcensoring}
\begin{proof}
Let $X=V_1 \ra \cdots \ra V_K=R_X$ be the post-confounded path. By the construction in Appendix~\ref{app:selfcensoring}, $p(X)$ is not identifiable from $p(X^*,R_X)$ in the graph of Figure~\ref{fig:selfcensoring}, which has the edges $X \ra R_X$, $X \ra X^*$ and $R_X \ra X^*$. We obtain $\sG$ from this graph by the operations of Definition~\ref{def:operations}. First, $K-2$ replacements of the first edge on the path that starts from $X$ (operation~\ref{op:replaceedge}) produce the post-confounded path with $V_2,\ldots,V_{K-1} \in \+O$. Second, the other vertices of $\sG$ except the proxies are added by operation~\ref{op:addvertex}, the members of $\+O \cup \+X$ into $\+O$ and the members of $\+R$ into $\+R$. Third, each member $Z$ of $\+X \setminus X$ is moved from $\+O$ to $\+X$ by operation~\ref{op:proxy}, which assigns $R_Z$ as the response indicator of $Z$ and adds the proxy $Z^*$. Fourth, the remaining edges of $\sG$ are added by operation~\ref{op:addedge}. 
The observed data law $p(X^*,R_X)$ is transformed into the observed data law of $\sG$, and the query $p(X)$ is not modified. By Theorem~\ref{thm:nonfaithful}, $p(X)$ is not identifiable from $p(\+O,\+X^*,\+R)$ in $\sG$, and by Corollary~\ref{cor:datafaithful}, it is faithfully nonidentifiable with respect to $\+O \cup \+X$. If no member of $\+R$ has children in $\+R$, Corollary~\ref{cor:faithfulization} applies because the observed data law is not conditioned on members of $\+R$, and $p(X)$ is faithfully nonidentifiable.
\end{proof}

\restateresult{Corollary}{cor:crisscross}{\stmtcrisscross}
\begin{proof}
Let $\sG'$ be the criss-cross structure for $X$ and $Y$, together with the proxies $X^*$ and $Y^*$, where the edge between $X$ and $Y$ and the edge between $R_X$ and $R_Y$ have the same directions as the corresponding post-confounded paths in $\sG$. The query $p(X,Y)$ is not identifiable from $p(X^*,Y^*,R_X,R_Y)$ in $\sG'$ (\citealp{nabi2023testability}; Appendix~\ref{app:crisscross}). Each of the four edges of the criss-cross structure is turned into the corresponding post-confounded path by edge replacements as explained after Definition~\ref{def:postconfoundedpath}. The mediators of the edge between $R_X$ and $R_Y$ belong to $\+R$, and the other mediators belong to $\+O$. As the post-confounded paths have no common intermediate vertices and their intermediate vertices differ from $X$ and $Y$, the replacements produce the four post-confounded paths of $\sG$. The other vertices and edges of $\sG$ are added as in the proof of Corollary~\ref{cor:selfcensoring}. A mediator in $\+R$ can be assigned as a response indicator by operation~\ref{op:proxy} because it has no children in $\+X^*$. The claim follows from Corollary~\ref{cor:datafaithful}.
\end{proof}

\end{document}